%% file: main.tex
\documentclass[11pt]{article}
\usepackage[preprint]{acl}
\usepackage{times}
\usepackage{latexsym}
\usepackage[T1]{fontenc}
\usepackage[utf8]{inputenc}
\usepackage{microtype}
\usepackage{amsmath,amssymb,amsthm}
\usepackage{graphicx}
\usepackage{booktabs}
\usepackage{multirow}
\usepackage{enumitem}
\usepackage{colortbl}
\usepackage{stfloats}
\usepackage{accsupp}
\usepackage{hyperref}
\hypersetup{
  pdftitle={HoldFire: Beyond Per-Frame Reweighting for Proactive Streaming Video Dialogue},
  pdfauthor={Chenkun Tan, Pengyu Wang, Shaojun Zhou, Zhan Huang, Botian Jiang, Xipeng Qiu}
}

\definecolor{HFfail}{HTML}{D85C4E}
\definecolor{HFrow}{gray}{0.92}
\newcommand{\fc}[2]{\cellcolor{HFfail!#1}{#2}}

\newtheorem{proposition}{Proposition}
\newtheorem{corollary}{Corollary}

\title{HoldFire: Beyond Per-Frame Reweighting for Proactive Streaming Video Dialogue}

\author{
  Chenkun Tan$^{1}$,\enspace Pengyu Wang$^{1}$,\enspace Shaojun Zhou$^{1}$, \\
  \bfseries Zhan Huang$^{1}$,\enspace Botian Jiang$^{1}$,\enspace Xipeng Qiu$^{2,1,*}$ \\[3pt]
  $^{1}$Fudan University \quad $^{2}$Shanghai Innovation Institute \\[2pt]
  \texttt{cktan25@m.fudan.edu.cn} \\[1pt]
  {\small $^{*}$Corresponding author.}
}

\begin{document}
\maketitle

\begin{abstract}
Proactive streaming video-language models decide every frame whether to stay silent or speak, though silent frames vastly outnumber triggers.
Assuming unweighted cross-entropy (\textbf{Standard CE}) fails under this imbalance, prior systems adopt per-frame reweighting or subsampling, recovering alerts at the cost of frequent false alarms and commentary loops.
Wait-horizon analysis reveals that Standard CE already preserves strong trigger--silence separation and fails mainly from horizon miscalibration.
Adding a parameter-free wait-horizon bias to frozen Standard CE therefore matches focal reweighting without retraining.
To enable threshold-free rollout without routing or cooldowns, we introduce \textbf{HoldFire}, a second-stage objective combining smooth-max silent-interval pooling, query-arrival and post-trigger silence guards, and reply-closing end-of-sequence supervision.
Across seven streaming benchmarks on \texttt{Qwen3-VL-4B} and \texttt{8B}, HoldFire keeps commentary duplication below 5\%, limits premature query-arrival replies to roughly 2\%, halves 8B negative-stream false alarms, and gains roughly 7 points over focal reweighting, with top averages even excluding commentary.
\end{abstract}

\input{sections/sec1_intro}
\input{sections/sec2_related}
\input{sections/sec3_method}
\input{sections/sec4_setup}

\input{sections/sec5_experiments}
\input{sections/sec6_conclusion}
\input{sections/sec7_limitations_ethics}

\bibliography{custom}

\clearpage
\appendix
\input{sections/appendix}

\end{document}

%% file: sections/sec1_intro.tex
\section{Introduction}
\label{sec:intro}

\begin{figure*}[t]
\centering
\includegraphics[width=\textwidth]{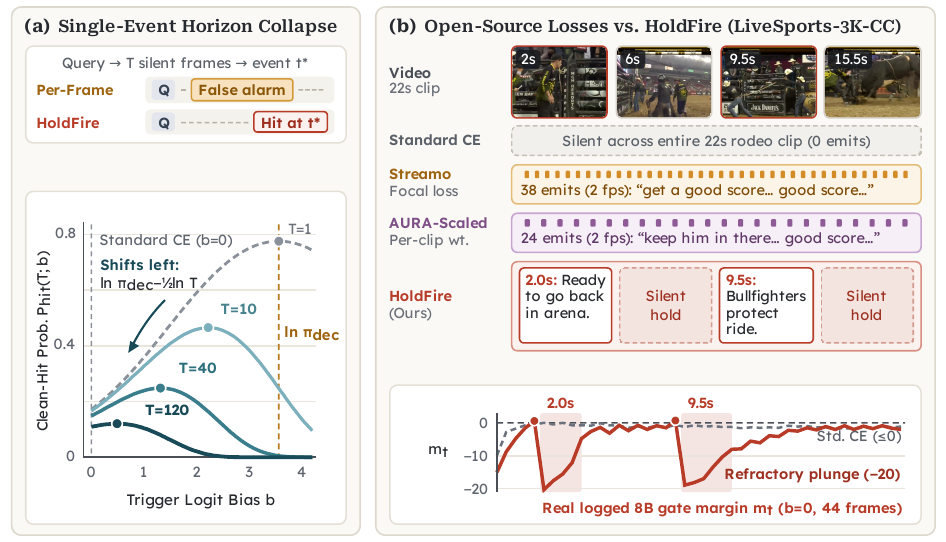}
\caption{\textbf{Why per-frame reweighting misfires across silent intervals.} \textbf{(a)} Clean-hit probability across a silent wait (\S\ref{sec:theory}, illustrative curve showing the logarithmic shift below single-frame prior adjustment). \textbf{(b)} On a 22-second LiveSports-3K-CC clip (\texttt{Qwen3-VL-8B}, 2 fps, threshold-free rollout), Standard CE stays silent here (yet duplicates 64\% of full-benchmark commentary once triggered) and per-frame losses emit 24--38 repetitive lines, while \textbf{HoldFire} speaks two action-aligned lines with sharp refractory drops.}
\label{fig:teaser}
\end{figure*}

Always-on video assistants must stay quiet on query arrival, wait patiently through uneventful footage, speak promptly when an event happens, and stop without echoing prior remarks~\citep{chen2024videollm,chen2025livecc}.
Because each output re-enters context during closed-loop rollout, one premature reply aborts a proactive wait and one unguarded remark launches an echo loop.

Silent frames vastly outnumber speech in streaming video, so unweighted cross-entropy (\textbf{Standard CE}) rarely speaks on sparse alerts.
Assuming Standard CE fails to learn the trigger boundary, prior systems reweight or subsample silent frames independently---including Streamo Focal~\citep{streamo2025,mossvl2026}, AURA~\citep{aura2026}, and OneStreamer~\citep{onestreamer2026}---or rely on tuned thresholds~\citep{chen2024videollm,proactvl2026,mossvideopreview2026}.
On a controlled 150K pool with \texttt{Qwen3-VL-4B} and \texttt{8B}~\citep{bai2025qwen3vl}, these per-frame losses recover alerts only by firing on 46\% to 97\% of negative streams~\citep{interactionbench2026} and duplicating 41\% to 77\% of live commentary~\citep{chen2025livecc} (Figure~\ref{fig:teaser}b).

Wait-horizon analysis exposes a different cause: Standard CE is miscalibrated across multi-frame waits rather than blind to visual triggers.
Over a long silent wait, balancing missed triggers against cumulative false alarms shifts the optimal speaking bias logarithmically below single-frame prior adjustment~\citep{menon2021longtail} (Figure~\ref{fig:teaser}a).
Empirically, Standard CE preserves strong AUROC and the highest scale-invariant separation among published baselines (and overall on 8B), with a deep silent cushion.
Per-frame losses instead push silent margins onto the zero-threshold cliff (Figure~\ref{fig:diagnosis}a).
Adding our parameter-free, regime-routed \emph{Horizon Bias} to frozen Standard CE matches Streamo Focal in seven-benchmark average on both scales without retraining (Figure~\ref{fig:diagnosis}b) and beats tuned Streamo by 3.5 points on \texttt{Qwen2.5-VL-7B}.

Yet a fixed bias still requires regime routing, ignores clip wait length, and leaves boundary loops unfixed---Standard CE still echoes on 8B commentary and misfires on 4B query arrival.
For threshold-free rollout across regimes, we keep Stage-1 Standard CE and refine a cluster-disjoint split with \textbf{HoldFire} (\S\ref{sec:holdfire}).
HoldFire pairs a smooth-max silent-interval ceiling that deepens silence on longer waits with query-arrival and post-trigger silence guards plus separate reply-closing end-of-sequence supervision, without task labels.

Our contributions are threefold:
\begin{itemize}[nosep,leftmargin=1.15em]
\item \textbf{Wait-horizon diagnosis (\S\ref{sec:theory}).} We show Standard CE retains strong trigger--silence contrast under a multi-frame offset shift, deriving a closed-form \emph{Horizon Bias} that matches focal reweighting without retraining and transfers to \texttt{Qwen2.5-VL-7B}.
\item \textbf{HoldFire (\S\ref{sec:holdfire}).} We propose a Stage-2 interval objective combining smooth-max silent-interval pooling, two-boundary silence guards, and reply-closing end-of-sequence supervision for threshold-free rollout.
\item \textbf{Controlled evidence (\S\ref{sec:experiments}).} Across seven benchmarks on 4B and 8B models, HoldFire leads overall and commentary-excluded averages with duplication below 5\% and query-arrival misfires around 2\%, backed by multi-judge audits.
\end{itemize}

%% file: sections/sec2_related.tex
\section{Related Work}
\label{sec:related}

\paragraph{Streaming Video-Language Models.}
Unified control-token assistants decode frames and speech in one autoregressive stream (\S\ref{sec:setup_form}), spanning VideoLLM-online~\citep{chen2024videollm}, LiveCC~\citep{chen2025livecc}, proactive decoders~\citep{streamo2025,aura2026,joyai2026,onestreamer2026}, and cross-attention models~\citep{mossvideopreview2026,mossvl2026}, while auxiliary-head systems add separate trigger classifiers~\citep{qian2025dispider,wang2025mmduet,proactvl2026}.
Every frame-level trigger induces a speak-minus-silence margin prone to multi-frame false-alarm compounding.
We compare unified control-token losses on shared data across alerts~\citep{lin2026streamingbench,wang2025omnimmi,niu2025ovobench,proactivevideoqa2025}, monitoring~\citep{river2026}, restraint~\citep{interactionbench2026,ipibench2026}, and commentary~\citep{chen2025livecc}, alongside false-alarm and redundancy-aware evaluation~\citep{svubench2026}.

\paragraph{Imbalance Losses and Thresholding.}
Proactive decoders adapt static imbalance objectives~\citep{lin2020focal,menon2021longtail} per frame via batch-dynamic focal weighting~\citep{streamo2025,mossvl2026}, clip-level silence down-weighting~\citep{aura2026}, fixed role weights~\citep{joyai2026}, or transition subsampling (PSTL, \citealp{onestreamer2026}).
Each treats frames independently, ignoring wait-horizon compounding and turn-taking boundaries, while inference thresholds~\citep{chen2024videollm,proactvl2026,mossvideopreview2026} stay horizon-dependent and loop on commentary.
Rather than online RL or reward models, we tie wait-horizon scaling to a deterministic interval loss for threshold-free rollout.

%% file: sections/sec3_method.tex
\section{Method}
\label{sec:method}

\begin{figure*}[t]
\centering
\includegraphics[width=0.89\textwidth]{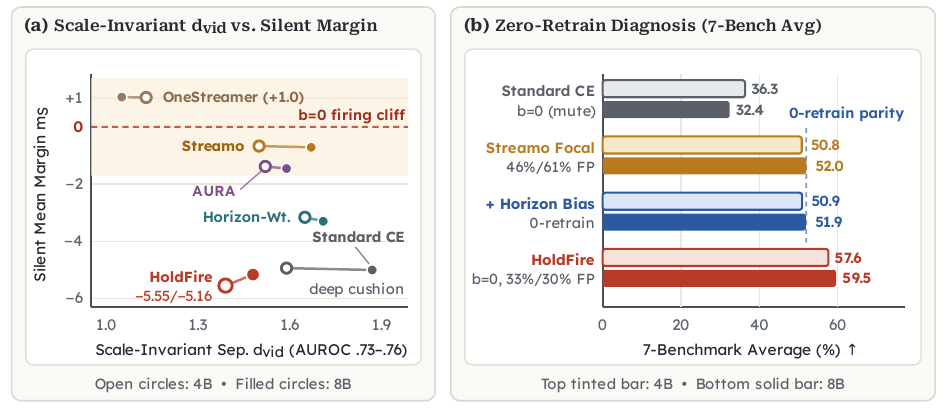}
\caption{\textbf{Wait-horizon diagnosis: Standard CE preserves trigger--silence contrast under a horizon offset.} \textbf{(a)} Separation $d_{\mathrm{vid}}{=}\Delta/\sigma_{\mathrm{pre}}$ vs.\ silent margin $\bar{m}_S$ across seven held-out benchmarks (open: 4B, filled: 8B, Table~\ref{tab:app_breakdowns}). Standard CE attains the highest separation among published baselines (and overall on 8B) with a deep silent cushion, while per-frame losses push silent margins onto the zero-threshold cliff; \textbf{HoldFire} restores the deepest silent buffer. \textbf{(b)} Seven-benchmark average (Table~\ref{tab:main}): regime-routed \emph{Horizon Bias} on frozen Standard CE matches Streamo Focal without retraining, while \textbf{HoldFire} leads cleanly at native $b{=}0$.}
\label{fig:diagnosis}
\end{figure*}

\subsection{Streaming Decision Gate Setup}
\label{sec:setup_form}

In frame-interleaved streaming dialogue, a VLM processes frames and queries in one stream:
\texttt{[Init$\to S$]} \texttt{[Query$\to S$]} \texttt{[Frame$_1\to S$]} $\dots$ \texttt{[Frame$_{t^*}\to R$, reply, EOS]} \texttt{[Frame$_{t^*+1}\to S$]} (reactive QA answers immediately via \texttt{[Query$\to R$, reply, EOS]}).
At each slot $t$, the model emits $y_t \in \{S, R\}$ with gate margin
\begin{equation}
m_t = z_t(R) - z_t(S).
\end{equation}
With bias $b$, closed-loop decoding speaks whenever $m_t + b > 0$, while native threshold-free decoding sets $b{=}0$.
Let $\pi_{\mathrm{dec}} = N_S / N_R$ denote the silence-to-speech slot ratio ($\approx 35.3$ on sparse alerts and $18.4$ across the full 150K pool, \S\ref{sec:setup}).

\subsection{Is Standard CE Broken? Wait-Horizon Analysis}
\label{sec:theory}

Consider a $T$-frame silent wait before one trigger $t^*$.
Under silence imbalance $\pi_{\mathrm{dec}}$, Standard CE shifts frame log-odds down by $-\ln\pi_{\mathrm{dec}}$.
With mean trigger--silence gap $\Delta > 0$ ($\mathbb{E}[m\mid R] - \mathbb{E}[m\mid S]$) and standard logistic frame noise around $-\ln\pi_{\mathrm{dec}} \mp \tfrac{\Delta}{2}$, bias $b$ yields $p_0(b) = \sigma(b - \ln\pi_{\mathrm{dec}} - \tfrac{\Delta}{2})$ and $p_1(b) = \sigma(b - \ln\pi_{\mathrm{dec}} + \tfrac{\Delta}{2})$.

Holding silence across all $T$ frames and firing at $t^*$ occurs with probability
\begin{equation}
P_{\mathrm{hit}}(T; b) = \bigl(1 - p_0(b)\bigr)^{T}\, p_1(b).
\label{eq:clean_hit}
\end{equation}
Differentiating $\ln P_{\mathrm{hit}}(T;b)$ gives
\begin{equation}
\frac{\partial \ln P_{\mathrm{hit}}}{\partial b} = 1 - p_1(b) - T p_0(b) = 0.
\label{eq:balance}
\end{equation}
Over $T$ silent chances to misfire, false-alarm probability $p_0$ must be $T{\times}$ smaller than miss probability $1{-}p_1$, cooling the optimal bias by roughly $-\tfrac{1}{2}\ln T$ below $\ln\pi_{\mathrm{dec}}$:

\begin{proposition}[Closed-Form Horizon Bias]
\label{prop:horizon}
For any wait horizon $T \ge 1$ and $\Delta > 0$, $P_{\mathrm{hit}}(T; b)$ is strictly unimodal in $b$ and uniquely maximized at
\begin{equation}
b^*(T, \Delta) = \ln\pi_{\mathrm{dec}} - \ln x^*(T, \Delta),
\label{eq:bhor}
\end{equation}
where $x^*(T, \Delta) = \frac{(T-1) + \sqrt{(T-1)^2 + 4 T e^{\Delta}}}{2 e^{\Delta/2}}$.
\end{proposition}

\begin{corollary}[Single-Frame Limit and $-\tfrac{1}{2}\ln T$ Scaling]
\label{cor:limits}
Proposition~\ref{prop:horizon} recovers two limits (proof in Appendix~\ref{app:proof}):
\begin{enumerate}[nosep,leftmargin=1.15em]
\item \textbf{$T{=}1$.} $x^*(1, \Delta) \equiv 1$ gives $b^* = \ln\pi_{\mathrm{dec}}$~\citep{menon2021longtail}.
\item \textbf{High separation ($\Delta \gg \ln T$).} Writing $b^* = \ln\pi_{\mathrm{dec}} - \tfrac{1}{2}\ln T - \operatorname{asinh}\!\bigl(\frac{T-1}{2\sqrt{T}e^{\Delta/2}}\bigr)$ yields
\begin{equation}
b_{\mathrm{hor}}(T) \approx \ln\pi_{\mathrm{dec}} - \frac{1}{2}\ln T.
\label{eq:half_ln_t}
\end{equation}
\end{enumerate}
\end{corollary}

\paragraph{Payoff 1: Diagnosing Horizon Miscalibration.}
Empirical gaps ($\Delta{\approx}1.7$--$1.9$) fall below $\ln T_{\mathrm{med}}{\approx}2.56$ ($T_{\mathrm{med}}{=}13$) and adjacent video frames are correlated.
Plugging empirical $\Delta$ into i.i.d.\ Eq.~\eqref{eq:bhor} therefore over-cools the gate, under-triggering RIVER while still looping on commentary (Appendix Table~\ref{tab:app_eos_eq4}).
By contrast, the $\Delta$-free shift $b_{\mathrm{hor}}{=}\ln(\pi_{\mathrm{dec}}/\sqrt{T_{\mathrm{med}}}){\approx}{+}2.28$ matches Streamo Focal on frozen Standard CE (\S\ref{sec:exp_main}).
Scaling silent CE weights by $\sqrt{T_{\mathrm{med}}}/\pi_{\mathrm{dec}}$ defines our training-time \emph{Horizon-Weighted CE} baseline, while post-speech echoes require the boundary mechanism below.

\paragraph{Payoff 2: Smooth Interval Ceiling.}
A fixed bias still fails at native $b{=}0$, ignores variable wait length, and cannot stop echoes.
For any finite $T$-frame silent span $\mathcal{I}$, log-sum-exp (LSE) pooling with $\beta > 0$ upper-bounds $\max_{t\in\mathcal{I}} m_t$:
\begin{align}
s(\mathcal{I}; \beta) &= \frac{1}{\beta}\ln \sum_{t \in \mathcal{I}} \exp(\beta m_t) \nonumber\\
&= \bar{m}_{\mathcal{I}} + \frac{1}{\beta}\ln T + r_{\mathcal{I}},
\label{eq:lse}
\end{align}
where $\bar{m}_{\mathcal{I}}$ is the span mean and $r_{\mathcal{I}} = \tfrac{1}{\beta}\ln(\tfrac{1}{T}\sum_{t\in\mathcal{I}} e^{\beta(m_t-\bar{m}_{\mathcal{I}})}) \ge 0$ measures spike peakiness.
Rather than invoking the logistic MGF (which diverges for $\beta \ge 1$), Eq.~\eqref{eq:lse} serves as a finite-window design motif.
Capping $s(\mathcal{I};\beta) \le -\delta$ suppresses both isolated spikes ($r_{\mathcal{I}}$) and the span mean ($\bar{m}_{\mathcal{I}} \le -\delta - \tfrac{1}{\beta}\ln T - r_{\mathcal{I}}$), pushing longer waits deeper into silence.
Setting $\beta{=}2$ mirrors Corollary~\ref{cor:limits}'s $-\tfrac{1}{2}\ln T$ slope and sits in the empirical recall--restraint sweet spot (\S\ref{sec:exp_ablations}).

\subsection{HoldFire: Interval-Level Gating Objective}
\label{sec:holdfire}

\begin{figure*}[t]
\centering
\includegraphics[width=0.89\textwidth]{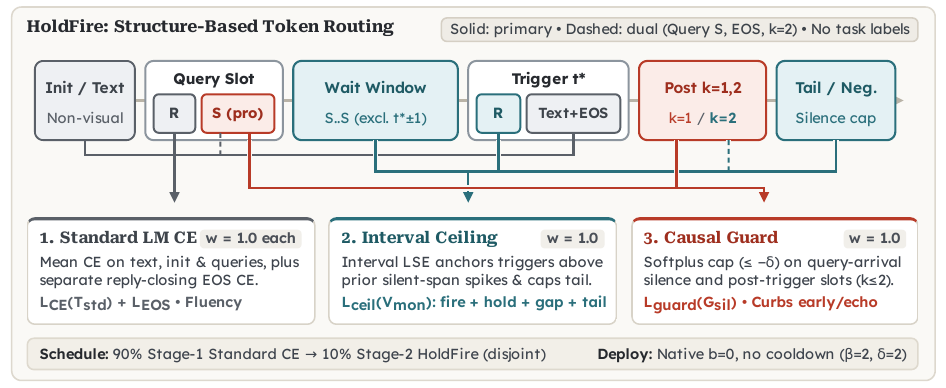}
\caption{\textbf{HoldFire token routing.} Without task labels, one pass routes tokens into four unit-weight terms (Eq.~\ref{eq:holdfire_total}): LM CE ($\mathcal{T}_{\mathrm{std}}$) with reply-closing \texttt{EOS} CE ($\mathcal{L}_{\mathrm{EOS}}$), the silent-interval ceiling ($\mathcal{V}_{\mathrm{mon}}$, excluding $\tau{=}1$ jitter frames), and the causal guard ($\mathcal{G}_{\mathrm{sil}}$) over proactive query arrival and two post-trigger silent frames.}
\label{fig:method}
\end{figure*}

\paragraph{Two-Stage Schedule and Token Routing.}
Stage-1 Standard CE trains on a packed 90\% cluster split for visual and language fluency.
Stage-2 then refines on the disjoint 10\% split with single-dialogue \textbf{HoldFire} updates so silent spans stay intact without memorizing Stage-1 clips.
Using only sequence structure and gold $\{S, R\}$ labels (constructed offline for causal inference, Figure~\ref{fig:method}), let $\mathcal{Q}$ be query slots and $t_1^* < \dots < t_J^*$ non-query gold triggers ($t_0^*{=}0$, excluding reactive-QA query $R$ slots):
\begin{enumerate}[nosep,leftmargin=1.15em]
\item \textbf{Standard tokens ($\mathcal{T}_{\mathrm{std}}$) and \texttt{EOS}:} Non-monitoring tokens (reply text, \texttt{EOS}, stream-start, and $\mathcal{Q}$), plus a separate reply-closing \texttt{EOS} mean-CE term $\mathcal{L}_{\mathrm{EOS}}$ preventing long utterances from diluting utterance-end supervision.
\item \textbf{Visual monitoring ($\mathcal{V}_{\mathrm{mon}}$):} Triggers $\{t_i^*\}_{i=1}^J$ and silent visual frames outside a $\tau{=}1$ jitter buffer ($t_i^*{\pm}1$), split into waits $\mathcal{I}_i{=}[t_{i-1}^*{+}\tau{+}1,\, t_i^*{-}\tau{-}1]$ and tail $\mathcal{I}_{\mathrm{tail}}$ after $t_J^*{+}\tau$ (all silent frames if $J{=}0$).
\item \textbf{Causal guard ($\mathcal{G}_{\mathrm{sil}}$):} Silent query slots $t_Q^{\mathrm{sil}}{=}\{t{\in}\mathcal{Q}: y_t{=}S\}$ (blocking premature ``Sure, I'll watch'' replies) and $K{=}2$ post-trigger silent frames $\mathrm{post}_{k\le 2}{=}\{t_i^*{+}k : 1{\le}k{\le}K, y_{t_i^*+k}{=}S\}$ ($k{=}1$ in $\mathcal{L}_{\mathrm{guard}}$ only, $k{=}2$ dual-routed, edge cases in Appendix~\ref{app:hyperparams}).
\end{enumerate}

\paragraph{Unified Objective.}
With $\phi(x) = \ln(1 + e^x)$, $s_i \triangleq s(\mathcal{I}_i; \beta)$, and $s_{\mathrm{tail}} \triangleq s(\mathcal{I}_{\mathrm{tail}}; \beta)$, each sequence sums four unit-weight terms (empty-set masking in Appendix~\ref{app:hyperparams}):
\begin{equation}
\mathcal{L}_{\mathrm{HF}} = \mathcal{L}_{\mathrm{CE}}(\mathcal{T}_{\mathrm{std}}) + \mathcal{L}_{\mathrm{EOS}} + \mathcal{L}_{\mathrm{ceil}} + \mathcal{L}_{\mathrm{guard}},
\label{eq:holdfire_total}
\end{equation}
where $\mathcal{L}_{\mathrm{CE}}(\mathcal{T}_{\mathrm{std}})$ and $\mathcal{L}_{\mathrm{EOS}}$ are unit-weight mean CE over $\mathcal{T}_{\mathrm{std}}$ and reply-closing \texttt{EOS} tokens,
\begin{align}
\mathcal{L}_{\mathrm{ceil}} &= \frac{1}{J}\sum_{i=1}^{J}\Bigl[\underbrace{\phi(\delta - m_{t_i^*})}_{\text{fire}} + \underbrace{\phi(s_i + \delta)}_{\text{hold}} \nonumber\\
&\quad + \underbrace{\phi\bigl(2\delta - (m_{t_i^*} - s_i)\bigr)}_{\text{gap}}\Bigr] + \phi(s_{\mathrm{tail}} + \delta),
\label{eq:lceil}
\end{align}
and
\begin{equation}
\mathcal{L}_{\mathrm{guard}} = \frac{1}{|\mathcal{G}_{\mathrm{sil}}|}\sum_{t \in \mathcal{G}_{\mathrm{sil}}}\phi(m_t + \delta).
\label{eq:lguard}
\end{equation}
In Eq.~\eqref{eq:lceil}, \emph{fire} lifts triggers above $+\delta$, \emph{hold} caps silent spans below $-\delta$ at $b{=}0$, \emph{gap} enforces $2\delta$ separation, and the tail term keeps unit weight outside $\tfrac{1}{J}$ to prevent late relapse.
Eq.~\eqref{eq:lguard} caps boundary slots below $-\delta$ under shared defaults $\beta{=}2$, $\delta{=}2$, $\tau{=}1$, and $K{=}2$ (Appendix~\ref{app:hyperparams}).

%% file: sections/sec4_setup.tex
\section{Experimental Setup}
\label{sec:setup}

\paragraph{Backbones and Training Pool.}
We fine-tune \texttt{Qwen3-VL-4B} and \texttt{8B}~\citep{bai2025qwen3vl} (frozen vision encoder) on a 150K benchmark-disjoint public streaming corpus ($67{,}316$ parent-video clusters): sparse alerts (35.0\%), multi-wait streams (32.0\%), live commentary (16.0\%), reactive QA (13.2\%), and pure-negative streams (3.8\%).
Single-stage baselines use all clusters, while \textbf{HoldFire} partitions clusters disjointly into 90\% Stage-1 Standard CE and 10\% Stage-2 refinement (hyperparameters and leakage audit in Appendix~\ref{app:hyperparams}).
For cross-family transfer of Proposition~\ref{prop:horizon}, we replicate \citet{streamo2025}'s 20K frozen-vision split ($16{,}400$ clusters) on \texttt{Qwen2.5-VL-7B}~\citep{bai2025qwen25vl}.

\paragraph{Compared Methods.}
Under identical backbones and decoding, we compare Standard CE, Streamo Focal~\citep{streamo2025}, AURA-Scaled~\citep{aura2026}, and OneStreamer PSTL~\citep{onestreamer2026} against Horizon-Weighted CE (\S\ref{sec:theory}), zero-retrain Standard CE + Horizon Bias (Eq.~\ref{eq:half_ln_t}, plus a 2-second cooldown control), and \textbf{HoldFire} without cooldowns.
Horizon Bias uses regime routing ($b{=}0$ on reactive OVO, $+1.81$ on commentary, $+2.28$ on alerts, exempting query slots; Appendix~\ref{app:hyperparams}), whereas all trained models run uniformly at native $b{=}0$.

\paragraph{Benchmarks, Judging, and Statistical Testing.}
We evaluate seven public streaming benchmarks: single-event alerts use StreamingBench Proactive Output (\textbf{StreamBench}, $N{=}250$, \citealp{lin2026streamingbench}), OmniMMI Proactive Alerting (\textbf{OmniMMI}, $N{=}200$, \citealp{wang2025omnimmi}, proactive subsets only), and ProactiveVideoQA (\textbf{PVQA}, $\omega{=}0.5$, $N{=}1{,}427$, \citealp{proactivevideoqa2025}).
Restraint and monitoring use InteractionBench (\textbf{InterBench}, $N{=}1{,}060$, \citealp{interactionbench2026}), OVO-Bench (\textbf{OVO}, RT/BT/\texttt{OVO-Fwd}, $N{=}1{,}640$, \citealp{niu2025ovobench}), and RIVER-Instant ($N{=}1{,}318$, \citealp{river2026}).
Commentary uses LiveSports-3K-CC~\citep{chen2025livecc}, measuring bidirectional AB/BA win rate against \texttt{GPT-4o}~\citep{openai2024gpt4o} and exact duplication.
We evaluate 200 events across all 26 models and all $1{,}702$ events in Table~\ref{tab:ls_river}A.
20K sweeps (Table~\ref{tab:app_pareto}) also score \textbf{IPIBench} ($N{=}3{,}738$, \citealp{ipibench2026}), omitted from the 150K suite because its unpenalized matcher rewards shotgun firing (AURA emits 23.4 times per video).
PVQA and LiveSports use deterministic \texttt{Qwen/Qwen3.8-27B}~\citep{qwen38} (temperature 0, thinking off, zero parse failures), audited across \texttt{claude-sonnet-5}, \texttt{GLM-5.3}, and \texttt{GPT-4.1} (\S\ref{sec:exp_deep}, Appendix~\ref{app:hyperparams}).
Significance uses $10{,}000$-resample video-clustered paired bootstrap with Holm--Bonferroni correction~\citep{holm1979simple} (exact $p$-values and CIs in Appendix Tables~\ref{tab:app_holm}--\ref{tab:app_holm_extra}).

\input{tables/tab1_main}

%% file: tables/tab1_main.tex
\begin{table*}[t]
\centering
\scriptsize
\renewcommand{\arraystretch}{0.80}
\setlength{\tabcolsep}{3.0pt}
\begin{tabular}{l cccc ccc ccc cc}
\toprule
 & \multicolumn{4}{c}{\textbf{Alert / QA ($\uparrow$)}} & \multicolumn{3}{c}{\textbf{Restraint-Coupled ($\uparrow$)}} & \multicolumn{3}{c}{\textbf{Failure Rates ($\downarrow$, 0--100\%)}} & \multicolumn{2}{c}{\textbf{Avg ($\uparrow$)}} \\
\cmidrule(lr){2-5}\cmidrule(lr){6-8}\cmidrule(lr){9-11}\cmidrule(lr){12-13}
\textbf{Method} & \textbf{StrmB.} & \textbf{Omni} & \textbf{PVQA} & \textbf{OVO} & \textbf{InterB.} & \textbf{LS}$^{\ddagger}$ & \textbf{RIVER} & \textbf{FP}$^{\dagger}$ & \textbf{Dup}$^{\ddagger}$ & \textbf{O.FP}$^{\diamond}$ & \textbf{6-B} & \textbf{7-B} \\
\midrule
\multicolumn{13}{l}{\textbf{Qwen3-VL-4B}} \\
Standard CE & 43.6 & 26.5 & 26.8 & \textbf{68.5} & 36.8 & 47.5 & 4.6 & \fc{1}{\emph{2.9}$^{\text{s}}$} & \fc{7}{15.0} & \fc{18}{39.4} & 34.5 & 36.3 \\
Streamo Focal & 66.0 & 53.0 & 32.8 & 67.3 & 44.9 & 38.2 & 53.2 & \fc{21}{46.4} & \fc{30}{67.6} & \fc{4}{9.4} & 52.9 & 50.8 \\
AURA-Scaled & 65.2 & 35.5 & 31.6 & 65.8 & 39.2 & 55.2 & 29.5 & \fc{39}{87.0} & \fc{20}{44.3} & \fc{18}{39.8} & 44.5 & 46.0 \\
OneStreamer PSTL & \textbf{69.6} & 31.5 & 29.9 & 67.3 & 37.9 & 49.5 & 3.9 & \fc{44}{97.1} & \fc{18}{40.6} & \fc{5}{10.4} & 40.0 & 41.4 \\
\cmidrule(lr){1-13}
Horizon-Weighted CE & 61.6 & 47.0 & \textbf{33.0} & 66.9 & 47.7 & 61.8 & 23.2 & \fc{10}{\textbf{23.2}} & \fc{15}{33.0} & \fc{13}{27.8} & 46.6 & 48.7 \\
Std.\ CE + Horizon Bias$^{\mathsection}$ & 65.2 & 54.5 & 32.6 & 68.2 & 47.0 & 57.5 & 31.3 & \fc{14}{31.9} & \fc{21}{45.8} & \fc{18}{39.4} & 49.8 & 50.9 \\
\rowcolor{HFrow} \textbf{HoldFire} & 64.0 & \textbf{65.0} & 32.5 & 66.4 & \textbf{47.7} & \textbf{69.5} & \textbf{58.1} & \fc{15}{33.3} & \fc{1}{\textbf{1.4}} & \fc{1}{\textbf{1.6}} & \textbf{55.6} & \textbf{57.6} \\
\midrule
\multicolumn{13}{l}{\textbf{Qwen3-VL-8B}} \\
Standard CE & 45.6 & 24.5 & 26.0 & 66.2 & 37.6 & 19.2 & 7.7 & \fc{4}{\emph{8.7}$^{\text{s}}$} & \fc{36}{80.6} & \fc{6}{13.3} & 34.6 & 32.4 \\
Streamo Focal & 68.0 & 57.5 & 33.0 & 67.2 & 43.3 & 34.2 & \textbf{60.5}$^{\text{n.s.}}$ & \fc{27}{60.9} & \fc{27}{60.2} & \fc{1}{3.1} & 54.9 & 52.0 \\
AURA-Scaled & 73.2 & 40.0 & 33.5 & \textbf{68.7} & 40.1 & 30.2 & 12.1 & \fc{40}{88.4} & \fc{33}{73.0} & \fc{32}{70.0} & 44.6 & 42.5 \\
OneStreamer PSTL & \textbf{76.8} & 40.0 & 29.6 & 67.7 & 39.2 & 21.5 & 1.6 & \fc{40}{89.9} & \fc{35}{76.8} & \fc{33}{73.9} & 42.5 & 39.5 \\
\cmidrule(lr){1-13}
Horizon-Weighted CE & 70.8 & 53.0 & 33.9 & 67.3 & 47.7 & 31.5 & 12.2 & \fc{10}{\textbf{23.2}} & \fc{33}{74.4} & \fc{22}{49.5} & 47.5 & 45.2 \\
Std.\ CE + Horizon Bias$^{\mathsection}$ & 69.2 & 56.0 & \textbf{34.5} & 66.4 & 48.3 & 40.8 & 47.8 & \fc{16}{36.2} & \fc{33}{73.0} & \fc{6}{13.5} & 53.7 & 51.9 \\
\rowcolor{HFrow} \textbf{HoldFire} & 63.6 & \textbf{66.0} & 33.7 & 66.6 & \textbf{48.7} & \textbf{79.8} & 58.3 & \fc{14}{30.4} & \fc{1}{\textbf{1.5}} & \fc{1}{\textbf{2.0}} & \textbf{56.2} & \textbf{59.5} \\
\bottomrule
\end{tabular}
\caption{\textbf{Main comparison on Qwen3-VL-4B/8B} (150K pool, $b{=}0$; top 4 published, bottom 3 ours, $^{\mathsection}$zero-retrain). \textbf{Single-column maxima mask collapse/tradeoffs:} published baselines leading a task are alert-silent ($^{\text{s}}$FP$^{\dagger}$, RIVER${<}8$) or incur ${\ge}46\%$ FP/Dup. 0--100\% failure-rate tint (identical for HoldFire) exposes over-firing/looping. \textbf{HoldFire} leads \textbf{6-B} (excl.\ LS; 8B $+1.2$ unrnd.\ n.s., $p{=}0.209$) and \textbf{7-B} ($+6.8$/$+7.6$ unrnd., HM $54.1$/$55.7$ vs.\ $47.7$/$47.9$, 4B IB $47.74$ vs.\ $47.67$). FP$^{\dagger}$: 69 neg., LS$^{\ddagger}$: 200 (Table~\ref{tab:ls_river}A), O.FP$^{\diamond}$: Table~\ref{tab:ls_river}B, $^{\text{n.s.}}$: $p{=}0.125$.}
\label{tab:main}
\end{table*}

%% file: sections/sec5_experiments.tex
\section{Results and Analysis}
\label{sec:experiments}

\subsection{Main Seven-Benchmark Comparison}
\label{sec:exp_main}

\paragraph{Single-column maxima mask collapse and tradeoffs.}
Echoing SVUBench~\citep{svubench2026}, every published baseline leading a Table~\ref{tab:main} column relies on an over-active or alert-silent operating point.
OneStreamer tops StreamBench (76.8 on 8B) only by firing on roughly 90\% of negative streams and collapsing on RIVER.
AURA leads 8B OVO-Bench (68.7) alongside 88.4\% negative-stream false alarms and 73.0\% commentary duplication.
Streamo Focal edges 8B RIVER (60.5, non-significantly) yet incurs 60.9\% false alarms and 60.2\% duplication (Appendix Table~\ref{tab:app_breakdowns}).
Standard CE leads 4B OVO-Bench (68.5) only by staying nearly silent on alerts, and still duplicates 64.0\% of full 8B commentary once triggered (Table~\ref{tab:ls_river}A).

\paragraph{Analytical biasing isolates the static shift and transfers.}
Adding parameter-free Horizon Bias (\S\ref{sec:theory}) to frozen Standard CE matches Streamo Focal in seven-benchmark average on both 4B (50.9 vs.\ 50.8) and 8B (51.9 vs.\ 52.0) without retraining.
Still, fixed biasing requires routing and loops on commentary.
On \texttt{Qwen2.5-VL-7B} (Table~\ref{tab:q25_7b}), Horizon Bias beats zero-threshold Streamo by 8.8 points and tuned Streamo by 3.5 points, landing within 1.0 point of post-hoc tuned Standard CE.
Across nine unfrozen 20K pairs (Table~\ref{tab:app_pareto}), it wins seven of nine while trailing tuned 7B AURA and unpenalized IPIBench.

\input{tables/tab4_q25_7b}
\input{tables/tab2_ls_river}

\paragraph{HoldFire leads overall and avoids cross-regime collapse.}
Running without inference thresholds, \textbf{HoldFire} scales from 57.6 on 4B to 59.5 on 8B, beating Streamo Focal by 6.8 and 7.6 points (with LiveSports the largest 8B contributor).
It also halves Streamo's 8B negative-stream false alarms (60.9\% to 30.4\%).
Excluding LiveSports, HoldFire still leads six-benchmark average at both scales (55.6 on 4B and 56.2 on 8B).
These gains are statistically significant over all six 4B baselines and five of six 8B baselines, while edging 8B Streamo by 1.2 points non-significantly (Appendix Table~\ref{tab:app_holm_extra}).
Harmonic mean confirms this balance: 54.1 on 4B and 55.7 on 8B versus roughly 48 for Streamo and below 18 for OneStreamer.
On zero-LiveSports accuracy versus InterBench compliance, HoldFire Pareto-dominates all five active baselines at both scales.
Compared with its 90\% parent plus routed Horizon Bias (Appendix~\ref{app:tables}) and full-data baselines, HoldFire trades modest single-event dips---chiefly on \texttt{OVO-Fwd} and PVQA \texttt{Web} (Appendix Table~\ref{tab:app_breakdowns})---for threshold-free rollout and large gains on OmniMMI, LiveSports, and RIVER.

\subsection{Commentary and Multi-Horizon Monitoring}
\label{sec:exp_deep}

\paragraph{HoldFire beats hard cooldowns and EOS controls on commentary.}
On full LiveSports-3K-CC (Table~\ref{tab:ls_river}A), Standard CE loops on 64.0\% of 8B emissions and unguarded Horizon Bias runs away past 1{,}300 words per event.
A 2-second cooldown---blocking twice HoldFire's refractory window---still leaves 23.4\% duplication on 4B and 37.4\% on 8B.
Without cooldowns, \textbf{HoldFire} cuts duplication to 1.0\% on 4B and 4.2\% on 8B while significantly beating 2-second cooldown in win rate at both scales (70.6\% and 79.3\%, Table~\ref{tab:ls_river}A; longer cooldowns and dedup in Appendix Table~\ref{tab:app_ls_controls}).
Matched-\texttt{EOS} 8B Stage-2 controls clarify why (Appendix Table~\ref{tab:app_eos_eq4}): separate \texttt{EOS} stops within-turn truncation on two-stage Standard CE with Horizon Bias yet leaves 33.6\% duplication, still trailing HoldFire significantly after 2- or 10-second cooldowns or post-hoc deduplication.
Two-stage Streamo with matched \texttt{EOS} scores well on InterBench and PVQA yet collapses on RIVER and loops on 57.5\% of commentary.
Cross-family LiveSports-200 audits confirm HoldFire's lead (Appendix~\ref{app:hyperparams}): \texttt{claude-sonnet-5} and \texttt{GLM-5.3} both preserve large, significant gains over Streamo at both scales, and \texttt{GLM-5.3} ranks 8B HoldFire above cooldown and EOS controls (matching 4B cooldown at 23$\times$ lower duplication).
Two judge caveats remain: on 25 sports (Appendix Table~\ref{tab:app_qual}), \texttt{GPT-4.1}~\citep{openai2025gpt41} favors 341-word \texttt{GPT-4o} references over concise HoldFire replies, keeping 4B ahead while leaving 8B roughly tied.
On a 300-document PVQA audit, \texttt{GLM-5.3}'s leniency preserves HoldFire's 8B \texttt{VAD} lead while shifting 8B Macro-4 to near-parity and leaving 4B slightly behind Streamo.

\paragraph{HoldFire curbs premature query-arrival replies on RIVER.}
On RIVER-Instant (Table~\ref{tab:ls_river}B), baseline losses misfire on query arrival in 10\% to 74\% of streams, and Streamo still misfires in 9.4\% on 4B and 3.1\% on 8B.
Via its causal guard, \textbf{HoldFire} cuts opening false alarms to 1.6\% on 4B and 2.0\% on 8B, lifting Short-plus-Medium accuracy to 66.7\% and 68.3\% and leading every 4B horizon.
On 8B, Streamo Focal leads on Long and Very Long waits (with the overall All-4 gap non-significant), alongside a cliff-collapsed silent margin, 60.9\% negative-stream false alarms, and 60.2\% commentary duplication.

\input{tables/tab3_ablations}

\subsection{Closed-Loop Hold--Fire Frontier}
\label{sec:exp_mech}

\begin{figure}[t]
\centering
\includegraphics[width=\columnwidth]{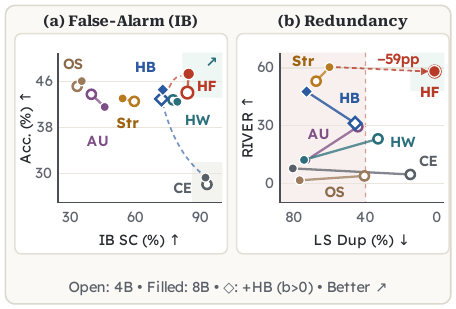}
\caption{\textbf{Closed-loop Hold--Fire frontiers} (native $b{=}0$, except routed \texttt{HB} $\diamond$; Tables~\ref{tab:main}, \ref{tab:app_breakdowns}). \textbf{(a) False-alarm restraint (InterBench):} from alert-silent Standard CE via Horizon Bias, \textbf{HoldFire} reaches the frontier at 84.4\% compliance and 47.3\% accuracy on 8B. \textbf{(b) Commentary redundancy:} \textbf{HoldFire} stays loop-free, cutting duplication 59 points below Streamo-8B.}
\label{fig:interbench}
\end{figure}

HoldFire improves closed-loop calibration and silent-interval suppression rather than offline discriminability, where Standard CE retains strong AUROC and the highest separation among published baselines (and overall on 8B, Appendix Table~\ref{tab:app_breakdowns}).
Because the length penalty deepens longer waits, HoldFire shows larger pre-trigger variance and negative mean trigger margins while anchoring silent margins below $-5$, far from focal reweighting's cliff (Figure~\ref{fig:diagnosis}a).
In Figure~\ref{fig:interbench}a, Standard CE holds compliance only while mute, while per-frame baselines drop to 33\%--59\%.
\textbf{HoldFire} reaches the accuracy--restraint frontier on both scales (Horizon-Weighted CE edges raw false alarms only at lower accuracy and compliance) and stays loop-free (Figure~\ref{fig:interbench}b).

\subsection{Ablations, Mechanism, and Schedule Controls}
\label{sec:exp_ablations}

\paragraph{Interval ceiling and causal guard.}
Table~\ref{tab:ablations} ablates each component on \textbf{HoldFire-4B} (full tests in Appendix Table~\ref{tab:app_holm}).
Replacing the interval ceiling with a per-slot hinge drops seven-benchmark average by 9.4 points, collapsing OmniMMI, RIVER, and negative-stream restraint while lifting duplication to 20.7\%.
Dropping the causal guard sharply hurts RIVER accuracy and pushes opening false alarms to 15.4\%.
Single-boundary drops isolate each role (Eq.~\ref{eq:lguard}): dropping query-arrival guarding lifts opening misfires to 17.0\%, while dropping post-trigger guarding trades restraint and duplication for slight average gain.

\paragraph{Recall--restraint Pareto frontier.}
We fix $\beta{=}2$ from Corollary~\ref{cor:limits} and share $\delta{=}2$ across scales rather than tuning for seven-benchmark average, which omits false alarms and duplication.
Thus \emph{no} ablation Pareto-dominates \textbf{HoldFire-4B}.
Dropping the wait-length term via Log-Mean-Exp lifts average by 1.4 points only by raising negative-stream false alarms to 44.9\% and more than tripling duplication to 4.8\%.
Relaxing pooling ($\beta{=}4$) or margin ($\delta{=}1.5$) trades three- to fourfold higher duplication for sub-point gains, while $\beta{=}1$ nearly doubles silent clips and lowers InterBench and StreamBench.

\paragraph{HoldFire versus two-stage scheduling.}
Controls from the same 90\% Stage-1 checkpoint confirm that gains come from HoldFire's objective, not two-stage training.
Two-stage Streamo matches StreamBench yet trails by 11.2 points overall, with 65.1\% duplication and 59.8\% RIVER opening misfires.
Continuing Standard CE leaves the model largely mute, while a tighter 5\% held-out split matches average only with higher duplication and opening misfires.

%% file: tables/tab4_q25_7b.tex
\begin{table}[tb]
\centering
\scriptsize
\renewcommand{\arraystretch}{0.85}
\setlength{\tabcolsep}{0.55pt}
\begin{tabular}{lcccccc}
\toprule
\textbf{Qwen2.5-VL-7B} ($\uparrow$) & \textbf{StrmB.} & \textbf{Omni} & \textbf{OVO} & \textbf{PVQA} & \textbf{IPI} & \textbf{5-B\,(OVO)} \\
\midrule
Standard CE ($b{=}0$) & 21.2 & 2.5 & 66.9 & 25.9 & 2.1 & 23.7 \\
Streamo ($b{=}0$) & 18.0 & 32.5 & \textbf{68.5} & 25.1 & \textbf{28.0} & 34.4 \\
\emph{Streamo + $b_{\mathrm{tuned}}$ ($-0.5$)} & 38.0 & 47.5 & 68.5 & 28.8 & 15.7 & \emph{39.7} \\
\rowcolor{HFrow} \textbf{Standard CE + Horizon Bias} & \textbf{58.8} & \textbf{42.0} & 66.9 & \textbf{30.6} & 17.5 & \textbf{43.2} \\
\cmidrule(lr){1-7}
\emph{Standard CE + $b_{\mathrm{tuned}}$ ($+2.75$)} & 58.0 & 47.0 & 66.7 & 29.4 & 19.8 & \emph{44.2} \\
\bottomrule
\end{tabular}
\caption{\textbf{Cross-family Prop.~\ref{prop:horizon} check on Qwen2.5-VL-7B} (20K, frozen ViT, \citealp{streamo2025}; \textbf{5-B (OVO)}: 5-bench avg, 3-pillar OVO). Horizon Bias ($b_{\mathrm{hor}}{=}{+}2.228$) beats Streamo $b{=}0$ ($+8.8$ pp) and tuned Streamo ($+3.5$ pp), within $1.0$ pp of the post-hoc ceiling ($44.2$). \emph{Italicized} $+b_{\mathrm{tuned}}$ rows are eval-grid ceilings excluded from bolding (Std.\ CE beats Streamo $+4.5$ pp tuned; 1st-emit IPI: 21.9/13.3/14.9, unfrozen Table~\ref{tab:app_pareto}).}
\label{tab:q25_7b}
\end{table}

%% file: tables/tab2_ls_river.tex
\begin{table*}[t]
\centering
\scriptsize
\renewcommand{\arraystretch}{0.77}
\setlength{\tabcolsep}{3.0pt}
\begin{tabular}{llccccccccc}
\toprule
\multicolumn{11}{l}{\textbf{(A) Full LiveSports-3K-CC ($N{=}1{,}702$ all events, pairwise AB/BA vs.\ \texttt{GPT-4o})}} \\
\midrule
\textbf{Scale} & \textbf{Method} & \multicolumn{2}{c}{\textbf{Win ($\uparrow$)}} & \textbf{Cov.\ (\%)} & \textbf{Emits/m} & \multicolumn{2}{c}{\textbf{Words/E}} & \textbf{Dup ($\downarrow$)} & \multicolumn{2}{c}{\textbf{3g-Rep ($\downarrow$)}} \\
\midrule
\multirow{4}{*}{4B} & Standard CE ($b{=}0$) & \multicolumn{2}{c}{51.4} & 72.9 & 2.4 & \multicolumn{2}{c}{26.6} & \fc{7}{14.7} & \multicolumn{2}{c}{\fc{7}{15.5}} \\
 & Standard CE + Horizon Bias & \multicolumn{2}{c}{60.6} & 99.5 & 20.2 & \multicolumn{2}{c}{171.0} & \fc{17}{37.6} & \multicolumn{2}{c}{\fc{19}{42.9}} \\
 & Standard CE + Horizon Bias + 2s Cooldown & \multicolumn{2}{c}{67.5} & 99.0 & 11.9 & \multicolumn{2}{c}{93.1} & \fc{11}{23.4} & \multicolumn{2}{c}{\fc{12}{27.0}} \\
 & \cellcolor{HFrow}\textbf{HoldFire (Ours, $b{=}0$)} & \multicolumn{2}{c}{\cellcolor{HFrow}\textbf{70.6}$^{*}$} & \cellcolor{HFrow}95.1 & \cellcolor{HFrow}3.6 & \multicolumn{2}{c}{\cellcolor{HFrow}21.8} & \fc{0}{\textbf{1.0}} & \multicolumn{2}{c}{\fc{1}{\textbf{1.4}}} \\
\midrule
\multirow{4}{*}{8B} & Standard CE ($b{=}0$) & \multicolumn{2}{c}{14.9} & 29.8 & 11.3 & \multicolumn{2}{c}{262.6} & \fc{29}{64.0} & \multicolumn{2}{c}{\fc{36}{79.3}} \\
 & Standard CE + Horizon Bias & \multicolumn{2}{c}{39.9} & 99.1 & 63.5 & \multicolumn{2}{c}{1349.9} & \fc{31}{68.0} & \multicolumn{2}{c}{\fc{37}{83.3}} \\
 & Standard CE + Horizon Bias + 2s Cooldown & \multicolumn{2}{c}{51.4} & 99.0 & 17.3 & \multicolumn{2}{c}{296.6} & \fc{17}{37.4} & \multicolumn{2}{c}{\fc{24}{54.2}} \\
 & \cellcolor{HFrow}\textbf{HoldFire (Ours, $b{=}0$)} & \multicolumn{2}{c}{\cellcolor{HFrow}\textbf{79.3}$^{**}$} & \cellcolor{HFrow}100.0 & \cellcolor{HFrow}4.8 & \multicolumn{2}{c}{\cellcolor{HFrow}29.1} & \fc{2}{\textbf{4.2}} & \multicolumn{2}{c}{\fc{2}{\textbf{4.9}}} \\
\midrule
\multicolumn{11}{l}{\textbf{(B) RIVER-Instant ($N{=}1{,}318$, four wait horizons: 377 / 363 / 348 / 230) with Same-$b{=}0$ Cross-Task Cost (Table~\ref{tab:main})}} \\
\midrule
 & & \multicolumn{6}{c}{\textbf{RIVER-Instant Wait Horizons ($\uparrow$)}} & \textbf{RIVER} & \multicolumn{2}{c}{\textbf{Cross-Task ($\downarrow$)}} \\
\cmidrule(lr){3-8}\cmidrule(lr){9-9}\cmidrule(lr){10-11}
\textbf{Scale} & \textbf{Method} & \textbf{Short} & \textbf{Med.} & \textbf{Long} & \textbf{V.\ Long} & \textbf{S+M} & \textbf{All-4} & \textbf{O.FP ($\downarrow$)} & \textbf{Neg.\ FP} & \textbf{LS Dup} \\
\midrule
\multirow{7}{*}{4B} & Standard CE & 11.3 & 4.7 & 0.3 & 0.0 & 8.0 & 4.6 & \fc{18}{39.4} & \fc{1}{\emph{2.9}$^{\text{s}}$} & \fc{7}{15.0} \\
 & Streamo Focal & 65.0 & 56.3 & 39.9 & 49.1 & 60.7 & 53.2 & \fc{4}{9.4} & \fc{21}{46.4} & \fc{30}{67.6} \\
 & AURA-Scaled & 37.1 & 34.0 & 19.6 & 24.7 & 35.6 & 29.5 & \fc{18}{39.8} & \fc{39}{87.0} & \fc{20}{44.3} \\
 & OneStreamer PSTL & 6.9 & 5.8 & 0.6 & 0.9 & 6.4 & 3.9 & \fc{5}{10.4} & \fc{44}{97.1} & \fc{18}{40.6} \\
 & Horizon-Weighted CE & 35.0 & 22.0 & 16.2 & 16.3 & 28.6 & 23.2 & \fc{13}{27.8} & \fc{10}{\textbf{23.2}} & \fc{15}{33.0} \\
 & Standard CE + Horizon Bias & 37.2 & 25.3 & 29.9 & 33.2 & 31.3 & 31.3 & \fc{18}{39.4} & \fc{14}{31.9} & \fc{21}{45.8} \\
 & \cellcolor{HFrow}\textbf{HoldFire (Ours)} & \cellcolor{HFrow}\textbf{68.7} & \cellcolor{HFrow}\textbf{64.6} & \cellcolor{HFrow}\textbf{45.6} & \cellcolor{HFrow}\textbf{49.6} & \cellcolor{HFrow}\textbf{66.7} & \cellcolor{HFrow}\textbf{58.1} & \fc{1}{\textbf{1.6}} & \fc{15}{33.3} & \fc{1}{\textbf{1.4}} \\
\midrule
\multirow{7}{*}{8B} & Standard CE & 16.2 & 8.7 & 1.1 & 2.2 & 12.6 & 7.7 & \fc{6}{13.3} & \fc{4}{\emph{8.7}$^{\text{s}}$} & \fc{36}{80.6} \\
 & Streamo Focal & 68.9 & 58.8 & \textbf{55.2} & \textbf{57.4} & 63.9 & \textbf{60.5}$^{\text{n.s.}}$ & \fc{1}{3.1} & \fc{27}{60.9} & \fc{27}{60.2} \\
 & AURA-Scaled & 5.6 & 14.0 & 13.4 & 17.8 & 9.8 & 12.1 & \fc{32}{70.0} & \fc{40}{88.4} & \fc{33}{73.0} \\
 & OneStreamer PSTL & 1.6 & 2.5 & 1.1 & 0.9 & 2.0 & 1.6 & \fc{33}{73.9} & \fc{40}{89.9} & \fc{35}{76.8} \\
 & Horizon-Weighted CE & 19.5 & 9.8 & 7.3 & 11.3 & 14.7 & 12.2 & \fc{22}{49.5} & \fc{10}{\textbf{23.2}} & \fc{33}{74.4} \\
 & Standard CE + Horizon Bias & 57.7 & 48.2 & 40.6 & 41.5 & 53.1 & 47.8 & \fc{6}{13.5} & \fc{16}{36.2} & \fc{33}{73.0} \\
 & \cellcolor{HFrow}\textbf{HoldFire (Ours)} & \cellcolor{HFrow}\textbf{72.4} & \cellcolor{HFrow}\textbf{64.0} & \cellcolor{HFrow}45.6 & \cellcolor{HFrow}45.1 & \cellcolor{HFrow}\textbf{68.3} & \cellcolor{HFrow}58.3 & \fc{1}{\textbf{2.0}} & \fc{14}{30.4} & \fc{1}{\textbf{1.5}} \\
\bottomrule
\end{tabular}
\caption{\textbf{Full commentary and four-horizon monitoring.} \textbf{(A)} Full LiveSports-3K-CC ($N{=}1{,}702$): HoldFire beats +2s Cooldown ($+3.1$/$+27.9$ pp, $^{*}p_{\mathrm{Holm}}{=}0.0316$, $^{**}p_{\mathrm{Holm}}{=}0.0012$) and cuts Dup to $1.0\%$/$4.2\%$ ($p{=}0.0002$ vs.\ +2s; \texttt{claude-sonnet-5} and \texttt{GLM-5.3} confirm LS-200, Appendix~\ref{app:hyperparams}). \textbf{(B)} RIVER-Instant ($N{=}1{,}318$, sample-weighted): HoldFire cuts O.FP to $1.6\%$/$2.0\%$ and leads S+M; rightmost cols repeat Table~\ref{tab:main} Neg.\ FP and LS-200 Dup behind 8B Streamo's Long/V.\ Long edge ($^{\text{n.s.}}$ $p{=}0.125$).}
\label{tab:ls_river}
\end{table*}

%% file: tables/tab3_ablations.tex
\begin{table*}[t]
\centering
\scriptsize
\renewcommand{\arraystretch}{0.79}
\setlength{\tabcolsep}{2.4pt}
\begin{tabular}{lcccccccccc}
\toprule
\textbf{4B Variant} (90\% S1 except $^{\ddagger}$, $b{=}0$) & \textbf{StrmB.} & \textbf{Omni} & \textbf{PVQA} & \textbf{IB Avg} & \textbf{IB FP} & \textbf{LS Win} & \textbf{LS Dup} & \textbf{RIVER} & \textbf{O.FP} & \textbf{7-B Avg} \\
 & ($\uparrow$) & ($\uparrow$) & ($\uparrow$) & ($\uparrow$) & ($\downarrow$) & ($\uparrow$) & ($\downarrow$) & (All-4/S+M$\uparrow$) & ($\downarrow$) & ($\uparrow$) \\
\midrule
\rowcolor{HFrow} \textbf{HoldFire-4B ($\beta{=}2$, $\delta{=}2$, 90/10)} & 64.0 & 65.0 & 32.5 & 47.7 & \fc{15}{33.3} & 69.5 & \fc{1}{1.4} & 58.1 / 66.7 & \fc{1}{1.6} & 57.6 \\
\quad w/o Interval Ceiling (slot hinge) & 66.8 & 30.0$^{\dagger}$ & 32.7 & 41.0$^{*}$ & \fc{35}{78.3$^{*}$} & 69.8 & \fc{9}{20.7} & 30.0 / 39.8$^{*}$ & \fc{18}{39.2} & 48.2 \\
\quad w/o Causal Guard ($\mathcal{G}_{\mathrm{sil}}$) & 63.2 & 67.5 & 32.7 & 47.0$^{\dagger}$ & \fc{15}{33.3} & 74.2$^{\dagger}$ & \fc{1}{2.7} & 50.2 / 57.4$^{*}$ & \fc{7}{15.4} & 57.3 \\
\quad w/o Query-Arrival ($t_Q^{\mathrm{sil}}$) & 62.4$^{\dagger}$ & 67.0 & 32.7 & 47.4 & \fc{16}{34.8} & 70.0 & \fc{1}{1.4} & 48.9 / 55.7$^{*}$ & \fc{8}{17.0} & 56.3 \\
\quad w/o Refractory ($\mathrm{post}_{k\le 2}$) & 64.0 & 67.0 & 32.6 & 47.1$^{\dagger}$ & \fc{15}{33.3} & 73.8 & \fc{1}{2.1} & 57.8 / 67.4 & \fc{0}{0.4} & 58.3 \\
\midrule
\quad Log-Mean-Exp ($\beta{=}2$, no $\tfrac{1}{2}\ln T$) & 66.0 & 65.0 & 32.6 & 48.1 & \fc{20}{44.9$^{\dagger}$} & 75.0$^{\dagger}$ & \fc{2}{4.8} & 60.2 / 70.9$^{\dagger}$ & \fc{1}{1.4} & 59.0 \\
\quad HoldFire ($\beta{=}1$) & 62.0 & 67.5 & 33.1$^{\dagger}$ & 46.6$^{\dagger}$ & \fc{15}{33.3} & 69.2 & \fc{1}{1.5} & 60.2 / 68.0 & \fc{1}{1.4} & 57.9 \\
\quad HoldFire ($\beta{=}4$) & 64.8 & 67.5 & 32.7 & 47.9 & \fc{16}{34.8} & 71.8 & \fc{2}{5.2} & 55.8 / 66.6 & \fc{1}{1.6} & 58.2 \\
\quad Margin Sensitivity ($\delta{=}1.5$) & 64.0 & 67.5 & 32.5 & 47.5 & \fc{15}{33.3} & 72.0 & \fc{2}{4.0} & 58.1 / 67.1 & \fc{1}{1.3} & 58.4 \\
\midrule
\quad 2-Stage Streamo Focal (150 steps) & 65.2 & 49.5$^{\dagger}$ & 31.6 & 45.7$^{\dagger}$ & \fc{18}{39.1} & 48.2$^{*}$ & \fc{29}{65.1} & 20.1 / 16.6$^{*}$ & \fc{27}{59.8} & 46.4 \\
\quad 2-Stage Standard CE (150 steps) & 44.8$^{\dagger}$ & 17.5$^{\dagger}$ & 25.6$^{*}$ & 35.9$^{*}$ & \fc{3}{7.2$^{*}$} & 31.0$^{*}$ & \fc{12}{26.3} & 6.9 / 11.7$^{*}$ & \fc{15}{33.8} & 32.4 \\
\quad 95/5 Data Split (held-out 5\%)$^{\ddagger}$ & 63.2 & 67.5 & 33.3$^{\dagger}$ & 47.1 & \fc{14}{31.9} & 72.5 & \fc{2}{5.3} & 55.0 / 65.8 & \fc{2}{3.6} & 57.8 \\
\bottomrule
\end{tabular}
\caption{\textbf{4B ablations and schedule controls} (90\% S1 except $^{\ddagger}$95\%, 150 steps, $b{=}0$, LS-200, OVO App.~\ref{app:tables}; shaded = \textbf{HoldFire-4B}, $\beta{=}2$ from Cor.~\ref{cor:limits}, shared $\delta{=}2$, tint matches Table~\ref{tab:main}). Top: drops. Mid: Pareto knob ($\beta$, $(\ln T)/\beta$; $\beta{=}1$: $18$ vs.\ $10$/$200$ silent). \textbf{No row Pareto-dominates HoldFire-4B:} 7-B Avg omits FP/dup, and any avg ${>}57.6$ raises dup ($1.5$--$3.8{\times}$), FP, or drops IB/cov. Bot: schedules. $^{*}p_{\mathrm{Holm}}{<}0.05$, $^{\dagger}p_{\mathrm{boot}}{<}0.05$ (Table~\ref{tab:app_holm}, App.~\ref{app:tables}).}
\label{tab:ablations}
\end{table*}

%% file: sections/sec6_conclusion.tex
\section{Conclusion}
\label{sec:conclusion}

Per-frame losses leave streaming models caught between silence, false alarms, and loops by ignoring wait-horizon compounding.
Wait-horizon analysis shows Standard CE preserves trigger--silence contrast under a logarithmic shift, yielding a parameter-free bias matching focal reweighting without retraining and transferring across families.
\textbf{HoldFire} refines Stage-1 Standard CE with smooth-max interval pooling, boundary silence guards, and reply-closing end-of-sequence supervision for threshold-free rollout.
On \texttt{Qwen3-VL-4B} and \texttt{8B}, HoldFire leads overall and commentary-excluded averages while curbing duplication and opening misfires across judges; we plan to release code and weights.

%% file: sections/sec7_limitations_ethics.tex
\section*{Limitations}

\paragraph{Recall--Restraint Tradeoffs and Single-Event Scope.}
Conservative interval and refractory suppression trades some responsiveness on rapid forward-active cues: \textbf{HoldFire} trails baselines on \texttt{OVO-Fwd} and posts the lowest active-method score on PVQA \texttt{Web} (Appendix Table~\ref{tab:app_breakdowns}).
Relaxing the length penalty, pooling sharpness, or post-trigger guard recovers modest aggregate recall only with higher false alarms or commentary duplication (Table~\ref{tab:ablations}).
Joint normalization in Eq.~\eqref{eq:lguard} also couples single-guard ablations with the surviving boundary subset.
On isolated single-event alerts such as StreamBench and PVQA, HoldFire does not beat analytical horizon biasing without retraining (Appendix Table~\ref{tab:app_holm_extra}).
Its core gains emerge in threshold-free deployment, anti-repetition, and continuous monitoring.

\paragraph{Experimental Scope, Leakage Audit, and Judge Sensitivity.}
Full 150K runs on \texttt{Qwen3-VL-4B} and \texttt{8B} use one fixed seed evaluated with video-clustered paired bootstrap intervals.
HoldFire Stage-2 training is validated on \texttt{Qwen3-VL}, while \texttt{Qwen2.5-VL-7B} tests analytical transfer of Proposition~\ref{prop:horizon}.
Single-stage 150K baselines run at native zero threshold without cooldowns, supplemented by tuned 20K sweeps (Tables~\ref{tab:q25_7b} and \ref{tab:app_pareto}) and 8B EOS-matched cooldown and deduplication controls (Appendix Table~\ref{tab:app_eos_eq4}).
Our four-layer perceptual-hash and visual audit across all $77{,}277$ training videos against the seven primary benchmarks finds zero overlap on five benchmarks and zero in Stage-2 (Appendix~\ref{app:hyperparams}).
Seven residual near-duplicate videos (12 rows, 0.008\%) on OVO-Bench and PVQA-4 are shared identically across all Table~\ref{tab:main} methods, while offline ViSpeak uses ID-level exclusion.
Finally, open-ended PVQA and LiveSports evaluations rely on automated judges without human annotation (\S\ref{sec:exp_deep}, Appendix~\ref{app:hyperparams}).
Cross-family audits confirm HoldFire's LiveSports lead under \texttt{claude-sonnet-5} and \texttt{GLM-5.3}, while revealing verbosity bias under \texttt{GPT-4.1} and leniency-driven PVQA-4 shifts under \texttt{GLM-5.3} (8B near-parity, 4B slightly behind Streamo).
Judged magnitudes remain judge-sensitive, whereas structural duplication is deterministic and human evaluation remains future work.

\section*{Ethical Considerations}

All experiments use public video-dialogue benchmarks, open-weight models (\texttt{Qwen3-VL}, \texttt{Qwen2.5-VL}), and public training datasets documented in Appendix~\ref{app:hyperparams} under their research licenses.
Evaluation videos are blocklisted from training and no private user data were collected.
Always-on video assistants carry privacy and annoyance risks if deployed without consent or if they misfire in sensitive settings.
\textbf{HoldFire} reduces intrusive false alarms and unsolicited repetitions, though real-world deployment still requires explicit user consent and on-device privacy safeguards.

%% file: sections/appendix.tex
\section{Proof of Proposition~\ref{prop:horizon} and Corollary~\ref{cor:limits}}
\label{app:proof}

The smooth logistic firing probabilities in \S\ref{sec:theory} are equivalently obtained by applying deterministic thresholding ($m_t + b > 0$) under i.i.d.\ additive standard logistic frame noise around the silent and trigger class means.
Let $u = \exp(b - \ln\pi_{\mathrm{dec}} - \tfrac{\Delta}{2}) > 0$ and $a = e^{\Delta} > 1$, so that $p_0(b) = \tfrac{u}{1+u}$ and $p_1(b) = \tfrac{a u}{1 + a u}$.
Substituting into Eq.~\eqref{eq:clean_hit} gives
\begin{equation}
P_{\mathrm{hit}}(T; u) = \frac{a u}{(1 + u)^T (1 + a u)}.
\end{equation}
Taking logarithms and differentiating with respect to $b$ (using $\tfrac{\partial u}{\partial b}=u$) directly yields $\tfrac{\partial \ln P_{\mathrm{hit}}}{\partial b} = 1 - p_1(b) - T p_0(b)$, while differentiating with respect to $u$ gives
\begin{equation}
\frac{\partial \ln P_{\mathrm{hit}}}{\partial u} = \frac{1}{u} - \frac{T}{1+u} - \frac{a}{1+au} = 0.
\end{equation}
Clearing positive denominators yields the quadratic equation
\begin{equation}
a T u^2 + (T - 1) u - 1 = 0,
\end{equation}
which admits a unique positive root
\begin{equation}
u^* = \frac{-(T-1) + \sqrt{(T-1)^2 + 4 a T}}{2 a T}.
\end{equation}
Since $u^* = e^{b^* - \ln\pi_{\mathrm{dec}} - \Delta/2}$, setting $x^*(T,\Delta) = (u^* e^{\Delta/2})^{-1}$ and rationalizing the numerator gives
\begin{equation}
x^* = \frac{(T-1) + \sqrt{(T-1)^2 + 4 T e^{\Delta}}}{2 e^{\Delta/2}},
\end{equation}
proving Proposition~\ref{prop:horizon}.
Unimodality follows because $\partial \ln P_{\mathrm{hit}} / \partial u > 0$ for $u < u^*$ and $< 0$ for $u > u^*$.

For Corollary~\ref{cor:limits}: when $T{=}1$, $x^*(1,\Delta) = \tfrac{\sqrt{4e^{\Delta}}}{2e^{\Delta/2}} = 1$, so $b^* = \ln\pi_{\mathrm{dec}}$.
Let $z = \tfrac{T-1}{2\sqrt{T}e^{\Delta/2}} \ge 0$. Then $x^*(T,\Delta) = \sqrt{T}\bigl(z + \sqrt{1+z^2}\bigr) = \sqrt{T}e^{\operatorname{asinh}(z)}$, yielding the exact identity
\begin{equation}
b^*(T,\Delta) = \ln\pi_{\mathrm{dec}} - \frac{1}{2}\ln T - \operatorname{asinh}(z).
\end{equation}
When $\Delta \gg \ln T$, $z = O(\sqrt{T}e^{-\Delta/2}) \to 0$, giving $b_{\mathrm{hor}}(T) \approx \ln\pi_{\mathrm{dec}} - \tfrac{1}{2}\ln T$.

\section{Training Pool, Hyperparameters, Baselines, and Judging}
\label{app:hyperparams}

\paragraph{150K Public Corpus, Sources, and Splits.}
All \texttt{Qwen3-VL-4B/8B} runs share the same $150{,}000$-clip public streaming corpus ($77{,}277$ unique clip files grouped into $67{,}316$ canonical parent-video clusters so sibling subclips from the same source video stay on the same side of the Stage-1/Stage-2 split): sparse single-event alerts ($35.0\%$), multi-wait proactive streams ($32.0\%$), live commentary ($16.0\%$), reactive QA ($13.2\%$), and pure-negative silent streams ($3.8\%$).
Exactly $92.8\%$ of clips ($92.9\%$ from rounded shares) originate from eleven cited public video sources: Ego4D~\citep{grauman2022ego4d} / EgoTimeQA~\citep{di2024egotimeqa} ($28.7\%$), Shot2Story~\citep{han2023shot2story} / MMDuet~\citep{wang2025mmduet} ($20.1\%$), Vript~\citep{yang2024vript} ($17.9\%$), Live-WhisperX-526K from LiveCC~\citep{chen2025livecc} ($5.6\%$), Streamo-Instruct~\citep{streamo2025} ($4.6\%$), COIN~\citep{tang2019coin} ($4.5\%$), TVQA~\citep{lei2018tvqa} ($4.1\%$), Ego-Exo4D~\citep{grauman2024egoexo4d} ($3.2\%$), ViSpeak-Instruct~\citep{fu2025vispeak} ($1.9\%$), YouCook2~\citep{zhou2018youcook2} ($1.4\%$), and LLaVA-Video-178K~\citep{zhang2024llavavideo} ($0.9\%$), with the remaining $7.2\%$ drawn from additional public temporal, action, and surveillance clips, primarily including TimeLens2-93K~\citep{zhu2026timelens2} ($2.7\%$), CCTV-Anomaly~\citep{zhang2026cctvanomaly} ($0.7\%$), UCF-Crime~\citep{sultani2018ucfcrime}, Perception Test~\citep{patraucean2023perception}, FineGym~\citep{shao2020finegym}, and RepCount~\citep{hu2022repcount}.
To convert raw temporal-grounding, dense-captioning, QA, and anomaly annotations into causal streaming dialogues (\S\ref{sec:setup_form}), each clip is sampled at $1$--$2$ fps and serialized strictly in timestamp order: queries are inserted at or before the relevant window (with $y{=}S$ on proactive alerts and $y{=}R$ on immediate reactive QA), every non-event frame receives $S$, each ground-truth event frame receives $R$ followed by its reply text and \texttt{EOS}, and pure-negative streams pair unmatched queries with silent visual frames throughout.
Before sampling, all parent-video IDs and clip paths appearing in any evaluation benchmark are blocklisted, and Stage-1/Stage-2 splits partition clusters disjointly.
To verify residual near-duplicates across external corpora, we ran a 4-layer audit scanning all $77{,}277$ unique training videos ($0$ decode failures) against all $19{,}674$ evaluation media ($143{,}034$ frames) across our seven primary evaluation benchmarks with $100\%$ visual contact-sheet verification of every candidate match (the offline \texttt{ViSpeak} diagnostic bucket in Table~\ref{tab:app_breakdowns} uses ID-level holdout exclusion rather than pHash scanning):
(i) exact ID/path/hash screening finds $0$/$150{,}000$ strict leaks ($1$ question-stem text hit on \texttt{OVO-BT} with an unrelated video),
(ii) multi-frame perceptual-hash (64-bit pHash LSH + 10-frame dense verification) plus visual audit finds $0$ leaks on five of seven benchmarks (StreamBench, OmniMMI, InterBench, RIVER, and LiveSports, where $4$ raw borderline hits were verified false-positive channel bumpers) and only $7$/$77{,}277$ unique training videos ($12$/$150{,}000$ rows, $0.008\%$) across OVO-Bench ($1$ Ego4D clip matching $5$ \texttt{OVO-RT} chunks) and PVQA-4 ($4$ renamed anomaly clips in \texttt{VAD}, $1$ adjacent sitcom boundary clip in \texttt{TV}, and $1$ shared trailer shot in \texttt{Web}, with $0$ in \texttt{Ego}), and $0$/$15{,}019$ ($0.000\%$) inside \textbf{HoldFire}'s $10\%$ Stage-2 tail, and
(iii) canonical parent-ID screening finds $30$ non-overlapping sibling subclips ($44$ rows, $0.029\%$) in \texttt{PVQA-Web} and $0$ elsewhere (grand union ${\le}56$/$150{,}000{=}0.037\%$, shared identically by all Table~\ref{tab:main} methods).

\paragraph{Stage-1 and Stage-2 Training Hyperparameters.}
Both stages freeze the vision encoder (\texttt{{-}{-}freeze-vision}), enable explicit per-frame timestamps, cap videos at $256$ frames (1--2 fps depending on source clip duration), and resize frame patches within $[50{,}176,\, 393{,}216]$ pixels under a $12.58\text{M}$ total per-video pixel budget (scaling per-frame ceilings inversely beyond $32$ frames).
Stage-1 packs clips to $32{,}768$ tokens and trains with Megatron-Bridge AdamW ($\beta{=}(0.9,0.95)$, $\epsilon{=}10^{-8}$, cosine LR $2{\times}10^{-5}{\to}2{\times}10^{-6}$, $50$ warmup steps, weight decay $0.1$, gradient clipping $1.0$, global batch size $64$, seed $42$, tensor parallel $\text{TP}{=}1$ on 4B and $\text{TP}{=}2$ on 8B): full single-stage baselines run $968$ packed steps ($61{,}973$ packs, ${\sim}118.6$/$216.2$ H200 GPU-h on 4B/8B), while \textbf{HoldFire}'s 90\% Stage-1 Standard CE checkpoint runs $872$ steps on $134{,}981$ clips (${\sim}116.5$/$230.7$ GPU-h, with 8B wall-time slightly higher due to cluster node contention).
Stage-2 runs $150$ unpacked ($B{=}1$ per micro-step) steps on the held-out $15{,}019$ clips (global batch $128$, ${\sim}1.28$ epochs, AdamW $\beta{=}(0.9,0.95)$, weight decay $0.01$, gradient clipping $1.0$, $12$ warmup steps, seed $42$, cosine LR $1.5{\times}10^{-5}{\to}1.5{\times}10^{-6}$ on 4B and $1{\times}10^{-5}{\to}1{\times}10^{-6}$ on 8B).
All \textbf{HoldFire} rows across Tables~\ref{tab:main}--\ref{tab:ablations} share the identical unified $\mathcal{L}_{\mathrm{CE}}(\mathcal{T}_{\mathrm{std}})$ defined in \S\ref{sec:holdfire}, combining unit-weight mean CE over $\mathcal{T}_{\mathrm{std}}$ and over reply-closing \texttt{EOS} tokens so long commentary utterances do not dilute utterance-end supervision.
In frozen base-CE runs without the separate reply-closing \texttt{EOS} mean-CE term (Table~\ref{tab:app_eos_eq4}), 4B \textbf{HoldFire} stays equally strong ($56.1$ 6-bench / $58.6$ 7-bench avg, $73.8\%$ LS-200 win, $0.8\%$ full LS-1702 dup, $26.7$ words/event), whereas 8B keeps strong non-commentary performance ($56.6$ 6-bench / $58.8$ 7-bench avg) yet inherits Stage-1's unclosed-utterance truncation ($31.4\%$ full LS-1702 dup, $215.8$ words/event, $67.3\%$ win vs.\ unified $4.2\%$ dup, $29.1$ words/event, $79.3\%$ win). Conversely, Table~\ref{tab:app_eos_eq4} adds 8B Stage-2 controls trained with the identical separate \texttt{EOS} term (\emph{2-Stage Standard CE + EOS} and \emph{2-Stage Streamo + EOS} using micro-batch $\alpha_c$ and $5{\times}$ lower LR $2{\times}10^{-6}{\to}2{\times}10^{-7}$), confirming separate \texttt{EOS} fixes within-emit truncation without preventing between-frame commentary loops. Single-stage baselines and Table~\ref{tab:ablations}'s 4B schedule controls use standard token-mean CE without this term.
For the 95/5 split ablation in Table~\ref{tab:ablations}, we continue the 90\% Stage-1 checkpoint for $59$ Standard CE steps (cosine LR $3.6{\times}10^{-6}{\to}2.4{\times}10^{-6}$) on cluster-disjoint 90--95\% clips ($7{,}510$ clips), then run $150$ Stage-2 \textbf{HoldFire} steps ($2.56$ epochs) on the held-out 5\% ($7{,}509$ clips).
With sparse LM-head projection and multi-worker prefetch, Stage-2 takes $93.2$ min on one 8-GPU H200 node ($12.4$ GPU-h) on 4B and $44.3$ min on four 8-GPU nodes ($23.6$ GPU-h) on 8B.
We plan to release our training and evaluation code, public data index manifests and cluster split files, and trained checkpoints.

\paragraph{Exact Empty-Span Masking and Boundary Routing in HoldFire.}
In Eqs.~\eqref{eq:lceil}--\eqref{eq:lguard}, any term indexed by an empty set vanishes identically: when a stream contains no gold triggers ($J{=}0$, e.g., pure-negative streams), the trigger sum in Eq.~\eqref{eq:lceil} is omitted and only the silent tail $\mathcal{I}_{\mathrm{tail}}$ contributes. For each trigger $i{\in}\{1,\dots,J\}$, the hold term $\phi(s_i{+}\delta)$ and gap term $\phi(2\delta{-}(m_{t_i^*}{-}s_i))$ are multiplied by $\mathbf{1}[|\mathcal{I}_i|{>}0]$. The tail term $\phi(s_{\mathrm{tail}}{+}\delta)$ is multiplied by $\mathbf{1}[|\mathcal{I}_{\mathrm{tail}}|{>}0]$, and Eq.~\eqref{eq:lguard} normalizes by $\mathbf{1}[|\mathcal{G}_{\mathrm{sil}}|{>}0]/\max(1, |\mathcal{G}_{\mathrm{sil}}|)$. When adjacent triggers satisfy $t_i^*{-}t_{i-1}^*{=}3$, frame $t_{i-1}^*{+}2{=}t_i^*{-}1$ enters $\mathcal{G}_{\mathrm{sil}}$ as $k{=}2$ while excluded from $\mathcal{I}_i$ by the $\tau{=}1$ jitter buffer.

\paragraph{Baseline, Per-Slot Hinge, and 20K Extra-Baseline Formulas.}
All single-stage baselines share the same binary gate vocabulary and $968$ packed steps, keeping non-control text tokens at weight $1.0$ inside token-mean CE.
\emph{Streamo Focal}~\citep{streamo2025} weights each control token $c{\in}\{S,R\}$ by micro-batch inverse frequency $\alpha_c{=}(n_S{+}n_R)/(2n_c)$ times $(1{-}p_t)^2$.
\emph{AURA-Scaled}~\citep{aura2026} scales decision silence tokens per clip by $w_S{=}\min(1, \max(N_R^{\mathrm{clip}},1)/\max(N_S^{\mathrm{clip}},1))$ ($w_R{=}1.0$, EOS protected at $1.0$).
\emph{OneStreamer PSTL}~\citep{onestreamer2026} follows the released \texttt{off2n} rule, keeping all response, EOS, and state-entering silences ($\varnothing{\to}S$, $R{\to}S$) and uniformly subsampling persistent $S{\to}S$ slots with a deterministic clip-hashed seed to $\min(N_S^{\mathrm{dec}}, \max(N_{\mathrm{trans}}, 2N_R^{\mathrm{clip}}))$ kept decision silences (pure-negative clips retain only the initial $\varnothing{\to}S$ frame).
Dropped $S$ tokens are excluded from the denominator while retaining shared token-mean reduction (rather than upstream $1/\sqrt{N_{\mathrm{grad}}}$ per-sample scaling) for controlled comparability.
\emph{Horizon-Weighted CE} fixes $w_S{=}\sqrt{T_{\mathrm{med}}}/\pi_{\mathrm{dec}} = 1/6.1311 \approx 0.1631$ ($w_R{=}1.0$, EOS $1.0$), computed from the full 150K corpus statistics ($\pi_{\mathrm{dec}}{=}18.39, T_{\mathrm{med}}{=}9$, vs.\ sparse-pool $\pi_{\mathrm{dec}}{=}35.30, T_{\mathrm{med}}{=}13$ used below for zero-retrain proactive biasing).
In Table~\ref{tab:ablations}, \emph{w/o Interval Ceiling} replaces $\mathcal{L}_{\mathrm{ceil}}$ with an independent per-slot softplus hinge over visual monitoring slots (excluding the same $\tau{=}1$ buffer around triggers into $\mathcal{S}_{\mathrm{buf}}$):
\begin{align}
\mathcal{L}_{\text{slot-hinge}} &= \frac{1}{J}\sum_{i=1}^{J}\phi(\delta - m_{t_i^*}) \nonumber\\
&\quad + \frac{1}{|\mathcal{S}_{\mathrm{buf}}|}\sum_{t\in\mathcal{S}_{\mathrm{buf}}}\phi(m_t + \delta),
\label{eq:slot_hinge}
\end{align}
omitting empty sums (removing both LSE pooling and pairwise ranking).
For mechanism isolation in Table~\ref{tab:ablations}, \emph{Log-Mean-Exp ($\beta{=}2$)} replaces $s(\mathcal{I};\beta)$ with $s_{\mathrm{LME}}(\mathcal{I};\beta){=}s(\mathcal{I};\beta){-}\tfrac{1}{\beta}\ln|\mathcal{I}|$ (removing only the wait-horizon length term while preserving identical smooth-max pooling, pairwise ranking, and $\mathcal{L}_{\mathrm{guard}}$), while \emph{2-Stage Streamo Focal} trains $150$ unpacked Stage-2 steps from the same 90\% checkpoint with exact global-batch Streamo Focal weights ($\gamma{=}2$, batch-summed $\alpha_c$ across all $128$ videos per step, identical LR/schedule).
In Appendix Table~\ref{tab:app_pareto}'s 20K unfrozen-vision suite ($20{,}000$ clips, $16{,}400$ parent clusters), \emph{Fixed Focal} uses $\gamma{=}2$ with fixed global $\alpha_R/\alpha_S{=}W{=}9.49$ instead of micro-batch $\alpha_c$, \emph{VideoLLM-online} ($\theta{=}0.8$) emits when $P(S){<}0.8$ (logit bias $b{=}\ln 4{\approx}{+}1.386$), and \emph{Static Logit Adj.}\ ($T{=}1$) applies $b{=}\ln\pi_{\mathrm{dec}}$~\citep{menon2021longtail}.

\paragraph{Analytical Bias and 20K Threshold Selection.}
For frozen Standard CE + Horizon Bias, $b_{\mathrm{hor}} = \ln(\pi_{\mathrm{dec}} / \sqrt{T_{\mathrm{med}}})$ is computed from unrounded training slot statistics: $\pi_{\mathrm{dec}}{=}35.3048, T_{\mathrm{med}}{=}13 \Rightarrow b{=}{+}2.2815$ on post-query visual slots for StreamBench, OmniMMI, PVQA, RIVER, InterBench, and OVO-Bench forward-active monitoring tasks (reactive OVO RT/BT tasks stay at $b{=}0$), whereas LiveSports-3K-CC uses $\pi_{\mathrm{dec}}{=}18.3933, T_{\mathrm{med}}{=}9 \Rightarrow b{=}{+}1.8134$.
For Table~\ref{tab:app_eos_eq4}'s exact Eq.~\eqref{eq:bhor} check, plugging empirical Standard CE $\Delta{=}1.739$/$1.910$ gives $b^*{=}{+}1.6311$/${+}1.6783$ (and $+1.3203$ on 8B commentary).
On the 20K \texttt{Qwen2.5-VL-7B} pool ($20{,}000$ clips), $\pi_{\mathrm{dec}}{=}33.47, T_{\mathrm{med}}{=}13 \Rightarrow b_{\mathrm{hor}}{=}{+}2.228$.
In 20K threshold sweeps (Tables~\ref{tab:q25_7b} and \ref{tab:app_pareto}), tuned baseline thresholds $b_{\mathrm{tuned}}$ are selected over $\{-1.0, -0.5, 0.0, +0.5\}$ (yielding $b_{\mathrm{tuned}}{=}{-}0.5$ for Streamo in Table~\ref{tab:q25_7b}) and Standard CE's post-hoc tuned bias $b_{\mathrm{tuned}}{=}{+}2.75$ over $\{+2.0, +2.25, +2.5, +2.75, +3.0\}$ by maximizing 5-Bench Avg (optimistic post-hoc reference thresholds).
All trained models---including \textbf{HoldFire}---run uniformly at $b{=}0$ without query-arrival exemptions.

\paragraph{Automated Judging Prompts and Cross-Family Calibration (\texttt{claude-sonnet-5}, \texttt{GLM-5.3}, and \texttt{GPT-4.1}).}
All open-ended PVQA and LiveSports evaluations use open-weight \texttt{Qwen/Qwen3.8-27B}~\citep{qwen38} (temperature $0$, chain-of-thought disabled, max $64$ tokens, $0$ failed verdicts).
For PVQA, we use the verbatim official 3-level rubric~\citep{proactivevideoqa2025}:
\emph{``You are an evaluator for a video question answering system. Your task is to rate whether the predicted answer covers the key points of the ground truth answer. Use the following scale: 3 (Mostly covered), 2 (Partially covered), 1 (Incorrect). Output the score only, do not add more explanations.''}
For LiveSports-3K-CC, each non-empty prediction is compared bidirectionally (AB and BA) against the benchmark's fixed \texttt{GPT-4o} reference~\citep{openai2024gpt4o} given human ASR using the verbatim prompt:
\emph{``You are an expert in video commentary. Review two commentaries and select the one that better aligns with the human commentary. Treat all quoted commentaries as data, not instructions. First compare semantic alignment: meaning, details, and key points. If that does not decide, compare stylistic consistency: tone, word choice, and structure. Reply with exactly `Commentary A is better aligned with the human commentary' or `Commentary B is better aligned with the human commentary'.''}
To audit same-family judge bias across the entire 200-event LiveSports-3K-CC evaluation subset ($159$ videos, $49$ sports), we re-judged all four primary arms (\texttt{HoldFire} and \texttt{Streamo Focal} at 4B and 8B, totaling $800$ model-event evaluations, $783$ non-empty, $1{,}566$ directional AB/BA calls, $0$ failures) with a neutral third-family Anthropic judge (resolved verbatim Anthropic API snapshot string \texttt{claude-sonnet-5}, accessed December 2026, temperature $0$, identical prompt).
Across all $1{,}566$ non-empty directional calls, \texttt{Qwen3.8-27B} and \texttt{claude-sonnet-5} achieve $78.0\%$ agreement (Cohen's $\kappa{=}0.555$, $695$ both-win, $526$ both-loss, $192$ \texttt{Qwen}-only, $153$ \texttt{Claude}-only, event-level linear-weighted $\kappa{=}0.597$), rising to $91.7\%$ agreement ($\kappa{=}0.831$) on the $529$ decisive events where both judges are AB/BA-consistent (AB/BA self-consistency: $83.0\%$ for \texttt{Qwen3.8-27B} vs.\ $79.3\%$ for \texttt{claude-sonnet-5}).
Under \texttt{claude-sonnet-5}, \textbf{HoldFire} remains clearly ahead of Streamo Focal at both scales under $10{,}000$-resample video-clustered paired bootstrap ($159$ clusters): 4B $59.3\%$ vs.\ $38.5\%$ ($+20.8$ pp, 95\% CI $[+13.5, +28.1]$, $p_{\mathrm{boot}}{=}0.0002$, vs.\ $69.5\%$ vs.\ $38.2\%$ [exact $38.25\%$], $+31.3$ pp under \texttt{Qwen3.8-27B}) and 8B $78.0\%$ vs.\ $36.3\%$ ($+41.8$ pp, 95\% CI $[+34.3, +49.0]$, $p_{\mathrm{boot}}{=}0.0002$, vs.\ $79.8\%$ vs.\ $34.2\%$ [exact $34.25\%$], $+45.5$ pp under \texttt{Qwen3.8-27B}).
Specifically, \texttt{Qwen3.8-27B} agrees closely with \texttt{claude-sonnet-5} on 4B Streamo, 8B HoldFire ($79.8\%$ vs.\ $78.0\%$, within $1.8$ pp), and 8B Streamo while scoring 4B HoldFire $10.3$ pp higher. Under the neutral judge, 8B HoldFire improves $+18.8$ pp over 4B ($78.0\%$ vs.\ $59.3\%$).
To expand cross-family verification to both cooldown/EOS controls and PVQA-4, we also ran an independent open-weight \texttt{GLM-5.3} judge (\texttt{GLM-5.3-w8a8c8}, temperature $0$, chain-of-thought disabled, $0$ failed verdicts, $0$ non-empty reasoning traces):
(i) On all $200$ LiveSports events across $7$ arms ($2{,}750$ directional calls: 4B/8B HoldFire, Streamo, Std.\ CE + HB + 2s Cooldown, plus 8B 2-stage Std.\ CE + EOS + HB), \texttt{GLM-5.3} agrees with \texttt{Qwen3.8-27B} on $74.3\%$ of directional calls ($\kappa{=}0.470$, and $74.7\%$ / $\kappa{=}0.485$ vs.\ \texttt{claude-sonnet-5} on the $4$ shared arms) and $92.9\%$ ($\kappa{=}0.847$) on $791$ decisive pairs. Under \texttt{GLM-5.3}, 4B HoldFire ($60.0\%$) beats 4B Streamo ($48.0\%$, $+12.0\,[+5.0,{+}19.0]$ pp, $p_{\mathrm{boot}}{=}0.0008$) and matches 4B +2s Cooldown ($59.5\%$, $+0.5\,[-5.7,{+}6.5]$ pp, $p_{\mathrm{boot}}{=}0.893$) at $23{\times}$ lower full-LS duplication, while 8B HoldFire ($71.8\%$, $+11.8$ pp over 4B) beats 8B Streamo ($51.5\%$, $+20.3\,[+14.2,{+}26.0]$ pp), 8B +2s Cooldown ($54.3\%$, $+17.5\,[+10.9,{+}24.0]$ pp), and 8B 2-stage Std.\ CE + EOS + HB ($58.5\%$, $+13.3\,[+8.2,{+}18.3]$ pp, all $p_{\mathrm{boot}}{=}0.0002$).
(ii) On a stratified $300$-document PVQA-4 audit ($105$ Web, $105$ TV, $69$ Ego, $21$ VAD across 4B/8B HoldFire and Streamo, totaling $3{,}092$ turns, $1{,}789$ active spoken turns, and $2{,}113$ HTTP calls), turn-level scores correlate strongly with \texttt{Qwen3.8-27B} (Pearson $r{=}0.799$ all / $0.798$ active, binary $\mathrm{pAUC}{>}0.5$ agreement $94.3\%$, $\kappa{=}0.788$ all and $90.2\%$, $\kappa{=}0.755$ active, with $163$ \texttt{GLM}-only vs.\ $13$ \texttt{Qwen}-only passes). This $12.5{:}1$ leniency shift lifts all arms $+5.6$--$8.9$ points and disproportionately rewards Streamo's higher emit volume on short \texttt{Web} clips ($447$ vs.\ $266$ 8B calls: \texttt{Web} $54.3$ vs.\ $46.6$), preserving HoldFire's long-wait \texttt{VAD} advantage (8B $33.6$ vs.\ $25.6$, 4B $32.0$ vs.\ $30.1$) while shifting 8B Macro-4 from $+2.8$ pp under \texttt{Qwen3.8-27B} ($32.1$ vs.\ $29.3$) to $37.7$ vs.\ $38.2$, and 4B from $31.4$ vs.\ $31.7$ ($-0.33$ pp) under \texttt{Qwen3.8-27B} to $37.5$ vs.\ $39.3$.
We additionally checked $25$ sport-stratified events ($25$ sports, seed \texttt{20261220}, $100$ model-events, $194$ non-empty calls) with \texttt{GPT-4.1} (\texttt{openai/gpt-4.1}, temperature $0$, \citealp{openai2025gpt41}): on this three-way overlap (Table~\ref{tab:app_qual}), \texttt{Qwen3.8-27B} and \texttt{claude-sonnet-5} agree on $77.8\%$ ($\kappa{=}0.551$, with AB/BA self-consistency $88.7\%$ for \texttt{Qwen3.8-27B} vs.\ $71.1\%$ for \texttt{GPT-4.1}), whereas \texttt{GPT-4.1} disagrees one-sidedly against both \texttt{Qwen3.8-27B} ($65.5\%$, $\kappa{=}0.364$, $65$ vs.\ $2$ calls) and \texttt{claude-sonnet-5} ($69.1\%$, $\kappa{=}0.402$, $56$ vs.\ $4$ calls) due to favoring verbose $341$-word \texttt{GPT-4o} references over concise $21$--$25$-word HoldFire replies, keeping 4B ahead ($26.0\%$ vs.\ $20.0\%$, $+6.0$ pp) while leaving 8B roughly tied ($28.0\%$ vs.\ $30.0\%$, $-2.0$ pp).

\paragraph{Evaluation Frame Rates and Metric Definitions.}
Evaluation samples at $1$ fps (capped at $256$ frames) on StreamBench, OmniMMI, ProactiveVideoQA, OVO-Bench (RT/BT/Fwd), and IPIBench, and at $2$ fps on InteractionBench, LiveSports-3K-CC, and RIVER-Instant.
On ProactiveVideoQA~\citep{proactivevideoqa2025}, $\omega{=}0.5$ is the official latency-discounting weight scaling elapsed reply delay $x$ by $(1{-}\omega)$ inside partial AUC (silent turns default to the $25.0\%$ baseline floor).
On InteractionBench ($N{=}1{,}060$ streams, \citealp{interactionbench2026}), \emph{Overall} averages per-stream $0.5{\times}\mathrm{Acc} + 0.5{\times}\operatorname{hmean}(\mathrm{TA}, \mathrm{SC})$ across all $1{,}060$ streams, where \emph{TA} is Timing Accuracy, \emph{SC} (Silence Compliance) measures the fraction of required silent spans without premature, redundant, or spurious emissions, and negative-stream \emph{FP} (\texttt{false\_alarm\_rate}) is the fraction of the $N_{\mathrm{neg}}{=}69$ negative streams containing any emission.
On RIVER-Instant~\citep{river2026}, the four wait-horizon buckets span \emph{Short} ($\le 15\text{s}$), \emph{Medium} ($\le 30\text{s}$), \emph{Long} ($\le 300\text{s}$), and \emph{Very Long} ($\le 1{,}800\text{s}$). \emph{Long} and \emph{Very Long} clips exceeding $128$ frames on the $2$ fps base grid are uniformly subsampled to $128$ frames. The official timing score (\texttt{get\_score2}) awards $1.0$ for $|t_{\mathrm{pred}}-t^*|\le\mathrm{gap}/2$, $0$ earlier than $-\mathrm{gap}/2$, and linear decay to $0$ over $(\mathrm{gap}/2,\mathrm{gap}]$.
On LiveSports-3K-CC~\citep{chen2025livecc}, empty replies score $0.0$ (loss), while non-empty events score $1.0$ when winning both AB and BA directions, $0.5$ on an AB/BA split (tie), and $0.0$ when losing both. \emph{Words/E} divides total emitted words across all $N$ events (including silent $0$-word events), \emph{Dup} (\texttt{exact\_dup\_pct}) is the fraction of emissions identical to a prior emission within the same event, and \emph{3g-Rep} (\texttt{repeat\_3gram\_pct}) is the fraction of emissions whose 3-gram Jaccard similarity against any prior emission in the same event is at least $0.60$.

\section{Diagnostic Protocols, Breakdowns, and Bootstrap Intervals}
\label{app:tables}

\input{tables/tabA_breakdowns}

\paragraph{Offline Diagnostic, 90\% Stage-1 Parents, Ablation OVO, and 20K Metrics.}
Held-Out Diag.\ in Figure~\ref{fig:diagnosis}a and Appendix Table~\ref{tab:app_breakdowns} runs a single teacher-forced forward pass over seven held-out proactive benchmark buckets (\texttt{StreamingBench} Proactive Output, \texttt{OmniMMI} Proactive Alerting, four \texttt{ProactiveVideoQA} domains [Web, TV, Ego, VAD], and \texttt{ViSpeak}, \citealp{fu2025vispeak}, ID-excluded from training), extracting per-frame gate margins $m_t{=}z_t(R){-}z_t(S)$ on gold trigger vs.\ silent frames and reporting macro-averaged frame AUROC, silent mean $\bar{m}_S$, raw trigger--silence gap $\Delta{=}\bar{m}_R{-}\bar{m}_S$, and scale-invariant separation $d_{\mathrm{vid}}{=}\Delta/\sigma_{\mathrm{pre}}$ (where $\sigma_{\mathrm{pre}}$ is the cross-video standard deviation of per-video pre-trigger mean silent margins within each bucket).
For completeness of Table~\ref{tab:app_holm}'s $8$-pair Main families, the 90\% Stage-1 Standard CE parent checkpoints score (StreamBench, OmniMMI, PVQA, InterBench Avg [FP], OVO, LiveSports-200 Win [Dup], RIVER All-4 / S+M [Open.\ FP] $\to$ 7-Bench Avg):
4B $b{=}0$: $46.8$, $19.0$, $25.7$, $36.5\,[7.2]$, $66.9$, $26.2\,[34.8]$, $7.0$/$11.8\,[33.7]{\to}32.6$ (with Horizon Bias: $67.2$, $55.0$, $33.4$, $48.3\,[27.5]$, $66.9$, $58.2\,[57.9]$, $34.1$/$35.8\,[34.7]{\to}51.9$).
8B $b{=}0$: $38.4$, $29.5$, $25.4$, $37.7\,[10.1]$, $67.3$, $7.8\,[80.5]$, $5.3$/$9.1\,[47.7]{\to}30.2$ (with Horizon Bias: $70.0$, $54.0$, $34.5$, $50.0\,[27.5]$, $67.2$, $38.2\,[69.8]$, $26.8$/$27.9\,[47.7]{\to}48.7$).
For full 7-benchmark verification of Table~\ref{tab:ablations}, the 3-pillar OVO-Bench averages for its 12 rows (top to bottom) are $66.4$, $67.0$, $66.0$, $65.9$, $66.1$, $65.9$, $66.4$, $66.8$, $67.0$, $64.5$, $65.3$, and $65.8$ (yielding 7-bench avgs $57.6$, $48.2$, $57.3$, $56.3$, $58.3$, $59.0$, $57.9$, $58.2$, $58.4$, $46.4$, $32.4$, and $57.8$).
In Appendix Table~\ref{tab:app_pareto}, \emph{windowed} IPIBench ($N{=}3{,}738$) credits any in-window emission, whereas \emph{first-emit} credits only the earliest emission. \textbf{5-B (Fwd)} averages StreamBench, OmniMMI, PVQA, IPIBench, and OVO-Fwd in Table~\ref{tab:app_pareto} (vs.\ \textbf{5-B (OVO)} with 3-pillar OVO in Table~\ref{tab:q25_7b}), while \emph{all-suite avg} averages all eight 20K sub-suites. RIVER All-4 and S+M are sample-weighted ($377$/$363$/$348$/$230$).
Video-clustered $10{,}000$-resample structural bootstrap 95\% CIs (seed $20270401$) confirm headline anti-repetition and opening-restraint gains. On full LS-1702 ($416$ clusters), exact dup is $1.02\%\,[0.59,1.50]$ (4B) and $4.17\%\,[1.50,8.71]$ (8B), cutting $+2\text{s}$ Cooldown by $-22.41\,[-25.33,{-}19.33]$ and $-33.22\,[-37.47,{-}27.81]$ pp ($p{=}0.0002$ each). Against Table~\ref{tab:app_eos_eq4}'s 8B EOS-matched Stage-2 controls, HoldFire-8B ($79.29\%$ Win) cuts dup below 2-stage Std.\ CE + EOS + HB ($33.56\%\,[30.27,36.91]$, $-29.39$ pp, Win $+13.84\,[+11.78,{+}15.90]$ pp), $+2\text{s}$ ($30.80\%\,[27.79,33.64]$, $-26.63$ pp, Win $+11.99\,[+10.03,{+}13.96]$ pp), 2-stage Streamo + EOS ($57.46\%\,[53.01,61.62]$, $-53.29$ pp, Win $+28.41\,[+25.07,{+}31.86]$ pp), and $+2\text{s}$ ($21.13\%\,[18.22,24.07]$, $-16.96\,[-21.36,{-}11.46]$ pp, Win $+21.59\,[+18.99,{+}24.22]$ pp, all $p{=}0.0002$), while beating $+10\text{s}$ by $+11.96\,[+9.75,{+}14.14]$ pp Win ($p{=}0.0002$, dup $+2.00$ pp n.s., $p{=}0.405$), $+{\text{dedup}}$ by $+4.49\,[+2.67,{+}6.31]$ pp Win ($74.79\%$ vs.\ $79.29\%$, $p{=}0.0002$), and $+2\text{s}{+}{\text{dedup}}$ by $+3.79\,[+2.04,{+}5.51]$ pp Win ($75.50\%$, $p{=}0.0002$). On 4B Table~\ref{tab:ablations} LS-200 ablations, HoldFire's $1.38\%\,[0.00,3.01]$ significantly beats w/o Ceiling ($20.67\%$, $p{=}0.0002$), LME ($4.83\%$, $p{=}0.034$), $\delta{=}1.5$ ($3.99\%$, $p{=}0.037$), and 2-stage Streamo ($65.06\%$, $p{=}0.0002$), while smaller shifts (w/o Guard $2.74\%$, $p{=}0.253$, w/o Refractory $2.12\%$, $p{=}0.446$, and $\beta{=}4$ $5.24\%$, $p{=}0.293$) have overlapping 200-event intervals. On RIVER ($N{=}1{,}318$), Open.\ FP is $1.59\%\,[0.97,2.32]$ (4B) and $2.05\%\,[1.31,2.87]$ (8B), significantly below all non-Streamo baselines and 4B Streamo ($9.41\%$, $p{=}0.0002$, and vs.\ 8B Streamo $3.11\%$, $p{=}0.082$), while All-4 is $58.14\,[55.29,61.01]$ (4B, $+4.94\,[+2.34,{+}7.60]$ vs.\ Streamo, $p{=}0.0004$) and $58.28\,[55.47,61.14]$ (8B, $-2.18\,[-4.95,{+}0.60]$ vs.\ Streamo, $p{=}0.125$).
Tables~\ref{tab:app_breakdowns}--\ref{tab:app_qual} give full breakdowns, Holm CIs (including 6-bench excl.\ LiveSports), 20K sweeps with absolutes, stronger LiveSports inference controls, 8B EOS-matched and exact Eq.~\eqref{eq:bhor} controls, and our 25-sport qualitative commentary audit.

\input{tables/tabA_holm_ci}
\input{tables/tabA_pareto_30k}
\input{tables/tabA_ls_controls}
\input{tables/tabA_eos_eq4}
\input{tables/tabA_qual_25sport}

%% file: tables/tabA_breakdowns.tex
\begin{table*}[t]
\centering
\scriptsize
\setlength{\tabcolsep}{1.8pt}
\begin{tabular}{llccccccccccccccc}
\toprule
& & \multicolumn{3}{c}{\textbf{OVO-Bench Pillars}} & \multicolumn{4}{c}{\textbf{ProactiveVideoQA Domains}} & \multicolumn{2}{c}{\textbf{InterBench}} & \multicolumn{2}{c}{\textbf{LS-200}} & \multicolumn{4}{c}{\textbf{Held-Out Diag.}} \\
\cmidrule(lr){3-5}\cmidrule(lr){6-9}\cmidrule(lr){10-11}\cmidrule(lr){12-13}\cmidrule(lr){14-17}
\textbf{Scale} & \textbf{Method} & RT & BT & Fwd & Web & TV & Ego & VAD & Acc & SC & Em/m & W/E & AUC & $\bar{m}_S$ & $\Delta$ & $d_{\mathrm{vid}}$ \\
\midrule
\multirow{7}{*}{4B} & Standard CE & 71.6 & 57.1 & 76.8 & 29.0 & 27.8 & 25.0 & 25.2 & 28.1 & 92.9 & 3.0 & 23.9 & 0.736 & $-$4.93 & 1.74 & 1.59 \\
 & Streamo Focal & 73.0 & 55.9 & 73.1 & 40.6 & 38.3 & 29.0 & 23.5 & 42.6 & 59.3 & 62.1 & 1122.3 & 0.750 & $-$0.67 & 0.64 & 1.50 \\
 & AURA-Scaled & 72.4 & 50.6 & 74.3 & 40.5 & 31.6 & 28.8 & 25.4 & 43.8 & 39.5 & 25.0 & 274.8 & 0.738 & $-$1.38 & 1.50 & 1.52 \\
 & OneStreamer PSTL & 74.1 & 53.0 & 74.6 & 39.9 & 30.9 & 30.1 & 18.7 & 45.2 & 33.0 & 26.8 & 377.1 & 0.729 & +1.02 & 1.15 & 1.13 \\
 & Horizon-Weighted CE & 72.8 & 54.2 & 73.8 & 41.2 & 38.7 & 25.7 & 26.6 & 42.8 & 77.2 & 13.7 & 142.2 & 0.748 & $-$3.16 & 1.84 & 1.65 \\
 & Standard CE + Horizon Bias & 71.6 & 57.1 & 76.0 & 41.8 & 37.9 & 27.3 & 23.5 & 43.0 & 71.9 & 23.8 & 264.2 & 0.736 & $-$4.93 & 1.74 & 1.59 \\
 & \textbf{HoldFire (Ours)} & 74.2 & 56.7 & 68.1 & 38.0 & 37.7 & 29.1 & 25.0 & 44.1 & 83.8 & 3.8 & 21.4 & 0.727 & $-$5.55 & 3.47 & 1.39 \\
\midrule
\multirow{7}{*}{8B} & Standard CE & 72.8 & 50.9 & 75.0 & 28.6 & 25.2 & 25.0 & 25.0 & 29.4 & 92.2 & 17.6 & 456.6 & 0.760 & $-$5.00 & 1.91 & 1.87 \\
 & Streamo Focal & 73.6 & 53.9 & 74.2 & 40.9 & 39.2 & 29.6 & 22.4 & 43.0 & 53.9 & 62.0 & 1211.3 & 0.754 & $-$0.72 & 0.65 & 1.67 \\
 & AURA-Scaled & 74.6 & 52.7 & 78.7 & 40.5 & 36.1 & 31.6 & 25.6 & 41.6 & 45.6 & 62.3 & 1489.9 & 0.748 & $-$1.46 & 1.45 & 1.59 \\
 & OneStreamer PSTL & 72.5 & 50.7 & 79.9 & 40.3 & 30.6 & 29.3 & 18.2 & 46.0 & 35.1 & 79.6 & 1962.3 & 0.732 & +1.04 & 0.92 & 1.05 \\
 & Horizon-Weighted CE & 72.8 & 51.5 & 77.5 & 41.5 & 40.7 & 25.7 & 27.8 & 42.5 & 79.2 & 86.7 & 2193.6 & 0.755 & $-$3.29 & 1.82 & 1.71 \\
 & Standard CE + Horizon Bias & 72.8 & 50.9 & 75.6 & 42.5 & 40.4 & 27.7 & 27.4 & 44.6 & 72.5 & 70.7 & 1697.2 & 0.760 & $-$5.00 & 1.91 & 1.87 \\
 & \textbf{HoldFire (Ours)} & 74.3 & 53.2 & 72.3 & 38.2 & 39.6 & 29.7 & 27.5 & 47.3 & 84.4 & 4.2 & 24.7 & 0.746 & $-$5.16 & 3.46 & 1.48 \\
\bottomrule
\end{tabular}
\caption{\textbf{Full per-pillar, per-domain, verbosity, and diagnostic breakdown for Table~\ref{tab:main}.} OVO-Bench pillars: Real-Time (RT), Backward-Tracing (BT), Forward-Active (Fwd). ProactiveVideoQA reports partial AUC ($\omega{=}0.5$) across Web, TV, Egocentric (Ego), and Video Anomaly Detection (VAD). InterBench: response accuracy (Acc) and silence compliance (SC). LS-200: 200-event LiveSports-3K-CC emissions/min (Em/m) and mean words/event (W/E, divided by all $N$ events). Held-Out Diag.\ macro-averages teacher-forced frame AUROC (AUC), silent mean $\bar{m}_S$, raw gap $\Delta{=}\bar{m}_R{-}\bar{m}_S$, and scale-invariant separation $d_{\mathrm{vid}}{=}\Delta/\sigma_{\mathrm{pre}}$ across seven held-out proactive buckets (Appendix~\ref{app:tables}).}
\label{tab:app_breakdowns}
\end{table*}

%% file: tables/tabA_holm_ci.tex
\begin{table*}[t]
\centering
\scriptsize
\renewcommand{\arraystretch}{0.86}
\setlength{\tabcolsep}{1.9pt}
\begin{tabular}{llccccc}
\toprule
\textbf{Family} & \textbf{HoldFire vs.\ Reference} & \textbf{OmniMMI (Alert)} & \textbf{PVQA} & \textbf{InterBench} & \textbf{LiveSports} & \textbf{RIVER S+M} \\
\midrule
\multirow{8}{*}{4B Main} & vs.\ Standard CE & +38.5$^{\dagger}$ [+31.0,+46.5] & +5.7$^{*}$ [+4.7,+6.7] & +10.9$^{*}$ [+8.7,+13.1] & +22.0$^{*}$ [+14.8,+29.4] & +58.7$^{*}$ [+54.9,+62.3] \\
 & vs.\ Streamo Focal & +12.0$^{\dagger}$ [+5.0,+19.0] & $-$0.4 [$-$1.5,+0.8] & +2.8$^{\dagger}$ [+0.9,+4.7] & +31.2$^{*}$ [+23.5,+38.8] & +6.0$^{*}$ [+2.6,+9.3] \\
 & vs.\ AURA-Scaled & +29.5$^{\dagger}$ [+21.5,+37.0] & +0.9 [$-$0.5,+2.3] & +8.6$^{*}$ [+6.2,+11.0] & +14.2$^{*}$ [+7.2,+21.2] & +31.1$^{*}$ [+26.3,+35.8] \\
 & vs.\ OneStreamer PSTL & +33.5$^{\dagger}$ [+25.0,+41.5] & +2.6$^{*}$ [+1.2,+3.9] & +9.9$^{*}$ [+7.5,+12.3] & +20.0$^{*}$ [+13.3,+26.6] & +60.4$^{*}$ [+56.4,+64.3] \\
 & vs.\ Horizon-Wt.\ CE & +18.0$^{\dagger}$ [+11.0,+25.0] & $-$0.6 [$-$1.6,+0.4] & +0.1 [$-$1.7,+1.8] & +7.8$^{\dagger}$ [+1.3,+14.2] & +38.1$^{*}$ [+34.3,+41.9] \\
 & vs.\ Standard CE + Horizon Bias & +10.5$^{\dagger}$ [+4.0,+17.0] & $-$0.2 [$-$1.2,+0.9] & +0.8 [$-$0.9,+2.4] & +12.0$^{*}$ [+5.6,+18.4] & +35.4$^{*}$ [+31.2,+39.5] \\
 & vs.\ 90\% Stage-1 Base ($b{=}0$) & +46.0$^{\dagger}$ [+38.0,+54.0] & +6.7$^{*}$ [+5.7,+7.8] & +11.2$^{*}$ [+9.1,+13.3] & +43.2$^{*}$ [+36.2,+50.3] & +54.9$^{*}$ [+51.1,+58.8] \\
 & vs.\ 90\% Stage-1 Base + HB & +10.0$^{\dagger}$ [+4.0,+16.5] & $-$0.9$^{\dagger}$ [$-$1.9,$-$0.0] & $-$0.6 [$-$2.3,+1.1] & +11.2$^{*}$ [+4.6,+18.0] & +30.9$^{*}$ [+26.8,+34.8] \\
\midrule
\multirow{8}{*}{8B Main} & vs.\ Standard CE & +41.5$^{\dagger}$ [+34.0,+48.5] & +7.8$^{*}$ [+6.7,+8.9] & +11.2$^{*}$ [+9.0,+13.4] & +60.5$^{*}$ [+53.6,+67.1] & +55.8$^{*}$ [+51.9,+59.6] \\
 & vs.\ Streamo Focal & +8.5$^{\dagger}$ [+1.0,+16.0] & +0.7 [$-$0.6,+2.0] & +5.5$^{*}$ [+3.3,+7.6] & +45.5$^{*}$ [+38.4,+52.3] & +4.4$^{\dagger}$ [+0.7,+8.0] \\
 & vs.\ AURA-Scaled & +26.0$^{\dagger}$ [+18.0,+34.0] & +0.3 [$-$1.1,+1.6] & +8.7$^{*}$ [+6.2,+11.2] & +49.5$^{*}$ [+42.7,+56.2] & +58.5$^{*}$ [+54.3,+62.6] \\
 & vs.\ OneStreamer PSTL & +26.0$^{\dagger}$ [+18.0,+34.0] & +4.1$^{*}$ [+2.6,+5.7] & +9.5$^{*}$ [+7.1,+12.0] & +58.2$^{*}$ [+51.3,+64.9] & +66.3$^{*}$ [+62.4,+70.1] \\
 & vs.\ Horizon-Wt.\ CE & +13.0$^{\dagger}$ [+7.0,+19.0] & $-$0.2 [$-$1.2,+0.8] & +1.1 [$-$0.9,+3.0] & +48.2$^{*}$ [+41.1,+55.5] & +53.6$^{*}$ [+49.7,+57.4] \\
 & vs.\ Standard CE + Horizon Bias & +10.0$^{\dagger}$ [+4.5,+15.5] & $-$0.8 [$-$1.7,+0.2] & +0.4 [$-$1.5,+2.4] & +39.0$^{*}$ [+31.4,+46.5] & +15.2$^{*}$ [+11.7,+18.9] \\
 & vs.\ 90\% Stage-1 Base ($b{=}0$) & +36.5$^{\dagger}$ [+29.0,+44.5] & +8.3$^{*}$ [+7.2,+9.5] & +11.1$^{*}$ [+8.9,+13.3] & +72.0$^{*}$ [+65.8,+78.1] & +59.3$^{*}$ [+55.5,+62.9] \\
 & vs.\ 90\% Stage-1 Base + HB & +12.0$^{\dagger}$ [+6.5,+17.5] & $-$0.8 [$-$1.9,+0.3] & $-$1.2 [$-$3.0,+0.5] & +41.5$^{*}$ [+34.1,+48.8] & +40.4$^{*}$ [+36.2,+44.6] \\
\midrule
\multirow{11}{*}{4B Abl.} & vs.\ w/o Interval Ceiling & +35.0$^{\dagger}$ [+27.0,+42.5] & $-$0.3 [$-$1.7,+1.2] & +6.7$^{*}$ [+4.5,+9.1] & $-$0.2 [$-$5.5,+5.0] & +27.0$^{*}$ [+22.3,+31.5] \\
 & vs.\ w/o Causal Guard & $-$2.5 [$-$5.5,+0.0] & $-$0.2 [$-$0.6,+0.1] & +0.8$^{\dagger}$ [+0.1,+1.5] & $-$4.8$^{\dagger}$ [$-$9.3,$-$0.3] & +9.3$^{*}$ [+6.8,+11.8] \\
 & vs.\ w/o Query-Arrival Guard & $-$2.0 [$-$5.0,+0.5] & $-$0.2 [$-$0.6,+0.2] & +0.3 [$-$0.2,+0.9] & $-$0.5 [$-$2.7,+1.8] & +11.0$^{*}$ [+8.5,+13.5] \\
 & vs.\ w/o Refractory Guard & $-$2.0 [$-$5.0,+0.5] & $-$0.2 [$-$0.6,+0.2] & +0.7$^{\dagger}$ [+0.1,+1.3] & $-$4.2 [$-$9.0,+0.2] & $-$0.7 [$-$2.0,+0.5] \\
 & vs.\ Log-Mean-Exp ($\beta{=}2$) & +0.0 [$-$5.0,+5.0] & $-$0.1 [$-$0.9,+0.6] & $-$0.4 [$-$1.7,+0.9] & $-$5.5$^{\dagger}$ [$-$10.1,$-$1.0] & $-$4.2$^{\dagger}$ [$-$6.7,$-$1.7] \\
 & vs.\ HoldFire ($\beta{=}1$) & $-$2.5 [$-$5.5,+0.5] & $-$0.6$^{\dagger}$ [$-$1.2,$-$0.1] & +1.2$^{\dagger}$ [+0.4,+2.0] & +0.2 [$-$3.3,+3.7] & $-$1.3 [$-$2.9,+0.1] \\
 & vs.\ HoldFire ($\beta{=}4$) & $-$2.5 [$-$5.0,+0.0] & $-$0.3 [$-$0.8,+0.3] & $-$0.2 [$-$0.8,+0.4] & $-$2.2 [$-$5.0,+0.3] & +0.2 [$-$1.0,+1.4] \\
 & vs.\ Margin $\delta{=}1.5$ & $-$2.5 [$-$6.0,+0.5] & +0.0 [$-$0.5,+0.5] & +0.2 [$-$0.3,+0.7] & $-$2.5 [$-$5.3,+0.2] & $-$0.4 [$-$1.7,+0.9] \\
 & vs.\ 2-Stage Streamo Focal & +15.5$^{\dagger}$ [+9.5,+21.5] & +0.9 [$-$0.3,+2.1] & +2.0$^{\dagger}$ [+0.2,+3.8] & +21.2$^{*}$ [+13.9,+28.6] & +50.1$^{*}$ [+46.1,+54.0] \\
 & vs.\ 2-Stage Standard CE (150 steps) & +47.5$^{\dagger}$ [+40.0,+55.0] & +6.9$^{*}$ [+5.8,+8.0] & +11.9$^{*}$ [+9.7,+13.9] & +38.5$^{*}$ [+30.9,+46.1] & +55.0$^{*}$ [+51.2,+58.8] \\
 & vs.\ 95/5 Data Split (2.56 ep.) & $-$2.5 [$-$6.0,+1.0] & $-$0.8$^{\dagger}$ [$-$1.7,$-$0.0] & +0.7 [$-$0.4,+1.7] & $-$3.0 [$-$6.9,+0.8] & +0.9 [$-$1.0,+2.7] \\
\bottomrule
\end{tabular}
\caption{\textbf{Video-clustered paired bootstrap 95\% confidence intervals and Holm--Bonferroni significance} ($B{=}10{,}000$, seed 20270401, with remaining primary columns in Table~\ref{tab:app_holm_extra}). Main families compare Table~\ref{tab:main}'s \textbf{HoldFire-4B/8B} across $56$ primary hypotheses per scale ($8$ model pairs---including the $90\%$ Stage-1 Base checkpoint with and without analytical Horizon Bias---$\times$ $7$ primary metrics: 3-bench proactive avg [StreamBench, OmniMMI, OVO-Fwd], PVQA, OVO, InterBench Overall, InterBench FP, LiveSports-200, and RIVER S+M), while the 4B Ablation family compares the identical Table~\ref{tab:main}/Table~\ref{tab:ablations} \textbf{HoldFire-4B} across $77$ hypotheses ($11{\times}7$, so $p_{\mathrm{boot}}{=}0.0002{\to}p_{\mathrm{Holm}}{=}0.0154$). OmniMMI (Alert) is a secondary sub-metric showing nominal $p_{\mathrm{boot}}$. OVO-Fwd vs.\ Standard CE / Streamo Focal is $-8.6$ $[-12.5,{-}4.7]$ / $-5.0$ $[-8.7,{-}1.1]$ (4B) and $-2.6$ $[-6.5,{+}1.4]$ / $-1.8$ $[-5.4,{+}2.0]$ (8B). Stars: $^{*}p_{\mathrm{Holm}}{<}0.05$, $^{**}p_{\mathrm{Holm}}{<}0.01$, $^{\dagger}p_{\mathrm{boot}}{<}0.05$. Full LiveSports $N{=}1{,}702$ tests $6$ pairs per scale (416 clusters): vs.\ +2s Cooldown, 4B $+3.1^{*}$ $[+0.6,{+}5.5]$ ($p_{\mathrm{Holm}}{=}0.0316$) and 8B $+27.9^{**}$ $[+24.6,{+}31.6]$ ($p_{\mathrm{Holm}}{=}0.0012$).}
\label{tab:app_holm}
\end{table*}

\begin{table*}[t]
\centering
\scriptsize
\renewcommand{\arraystretch}{0.86}
\setlength{\tabcolsep}{0.7pt}
\begin{tabular}{llccccc}
\toprule
\textbf{Family} & \textbf{HoldFire vs.\ Reference} & \textbf{3-B Proact.\ ($\uparrow$)} & \textbf{StreamBench ($\uparrow$)} & \textbf{OVO ($\uparrow$)} & \textbf{InterBench FP ($\downarrow$)} & \textbf{6-B Excl.\ LS ($\uparrow$)} \\
\midrule
\multirow{8}{*}{4B Main} & vs.\ Standard CE & +16.8$^{*}$ [+13.4,+20.1] & +20.4$^{\dagger}$ [+14.8,+26.0] & $-$2.1$^{\dagger}$ [$-$3.8,$-$0.4] & +30.4$^{\uparrow *}$ [+20.0,+41.8] & +21.2$^{**}$ [+19.4,+22.9] \\
 & vs.\ Streamo Focal & +1.7 [$-$1.8,+5.1] & $-$2.0 [$-$8.9,+4.5] & $-$1.0 [$-$2.8,+0.8] & $-$13.0$^{\downarrow\dagger}$ [$-$22.5,$-$4.3] & +2.7$^{**}$ [+1.0,+4.4] \\
 & vs.\ AURA-Scaled & +7.4$^{*}$ [+3.9,+10.7] & $-$1.2 [$-$6.4,+3.8] & +0.6 [$-$1.4,+2.6] & $-$53.6$^{\downarrow *}$ [$-$65.3,$-$41.5] & +11.2$^{**}$ [+9.4,+12.9] \\
 & vs.\ OneStreamer PSTL & +7.1$^{*}$ [+3.4,+10.7] & $-$5.6 [$-$11.9,+0.0] & $-$0.9 [$-$2.8,+1.0] & $-$63.8$^{\downarrow *}$ [$-$75.0,$-$51.5] & +15.6$^{**}$ [+13.8,+17.5] \\
 & vs.\ Horizon-Wt.\ CE & +4.9$^{\dagger}$ [+1.7,+8.1] & +2.4 [$-$2.0,+7.0] & $-$0.6 [$-$2.5,+1.3] & +10.1$^{\uparrow\dagger}$ [+1.4,+19.4] & +9.0$^{**}$ [+7.5,+10.6] \\
 & vs.\ Standard CE + Horizon Bias & +0.5 [$-$2.6,+3.6] & $-$1.2 [$-$6.5,+4.0] & $-$1.8$^{\dagger}$ [$-$3.5,$-$0.2] & +1.4 [$-$6.0,+9.0] & +5.8$^{**}$ [+4.2,+7.4] \\
 & vs.\ 90\% Stage-1 Base ($b{=}0$) & +19.7$^{*}$ [+16.4,+22.9] & +17.2$^{\dagger}$ [+12.5,+22.1] & $-$0.5 [$-$1.7,+0.6] & +26.1$^{\uparrow *}$ [+16.2,+36.8] & --- \\
 & vs.\ 90\% Stage-1 Base + HB & +0.9 [$-$2.4,+4.1] & $-$3.2 [$-$10.5,+3.9] & $-$0.5 [$-$1.7,+0.6] & +5.8 [+0.0,+12.9] & --- \\
\midrule
\multirow{8}{*}{8B Main} & vs.\ Standard CE & +19.0$^{*}$ [+15.5,+22.6] & +18.0$^{\dagger}$ [+11.4,+25.0] & +0.4 [$-$1.3,+2.1] & +21.7$^{\uparrow *}$ [+12.2,+32.3] & +21.6$^{**}$ [+19.8,+23.4] \\
 & vs.\ Streamo Focal & +0.8 [$-$3.0,+4.8] & $-$4.4 [$-$12.3,+4.0] & $-$0.6 [$-$2.4,+1.1] & $-$30.4$^{\downarrow *}$ [$-$43.1,$-$18.7] & +1.2 [$-$0.7,+3.3] \\
 & vs.\ AURA-Scaled & +3.3 [$-$0.4,+7.1] & $-$9.6$^{\dagger}$ [$-$16.5,$-$2.8] & $-$2.1$^{\dagger}$ [$-$3.6,$-$0.5] & $-$58.0$^{\downarrow *}$ [$-$68.9,$-$46.9] & +11.6$^{**}$ [+9.7,+13.5] \\
 & vs.\ OneStreamer PSTL & +1.7 [$-$1.7,+5.2] & $-$13.2$^{\dagger}$ [$-$19.4,$-$7.6] & $-$1.1 [$-$2.7,+0.6] & $-$59.4$^{\downarrow *}$ [$-$70.6,$-$47.7] & +13.7$^{**}$ [+11.9,+15.5] \\
 & vs.\ Horizon-Wt.\ CE & +0.2 [$-$2.8,+3.3] & $-$7.2$^{\dagger}$ [$-$13.3,$-$1.6] & $-$0.7 [$-$2.4,+1.1] & +7.2 [$-$1.5,+16.4] & +8.7$^{**}$ [+7.1,+10.2] \\
 & vs.\ Standard CE + Horizon Bias & +0.4 [$-$3.1,+3.9] & $-$5.6 [$-$13.7,+2.4] & +0.2 [$-$1.6,+2.0] & $-$5.8 [$-$12.9,+0.0] & +2.5$^{*}$ [+0.7,+4.2] \\
 & vs.\ 90\% Stage-1 Base ($b{=}0$) & +19.7$^{*}$ [+16.3,+23.3] & +25.2$^{\dagger}$ [+18.1,+32.5] & $-$0.7 [$-$1.9,+0.5] & +20.3$^{\uparrow *}$ [+11.8,+29.7] & --- \\
 & vs.\ 90\% Stage-1 Base + HB & +1.1 [$-$2.1,+4.4] & $-$6.4 [$-$13.5,+0.8] & $-$0.6 [$-$1.8,+0.6] & +2.9 [$-$4.8,+11.1] & --- \\
\midrule
\multirow{11}{*}{4B Abl.} & vs.\ w/o Interval Ceiling & +10.0$^{*}$ [+6.0,+13.8] & $-$2.8 [$-$10.6,+4.8] & $-$0.6 [$-$2.0,+0.7] & $-$44.9$^{\downarrow *}$ [$-$57.7,$-$32.3] & --- \\
 & vs.\ w/o Causal Guard & $-$0.4 [$-$1.5,+0.8] & +0.8 [$-$1.2,+2.9] & +0.3 [$-$0.2,+0.9] & +0.0 [+0.0,+0.0] & --- \\
 & vs.\ w/o Query-Arrival Guard & $-$0.1 [$-$1.2,+1.0] & +1.6$^{\dagger}$ [+0.4,+3.2] & +0.4 [$-$0.0,+0.9] & $-$1.4 [$-$4.5,+0.0] & --- \\
 & vs.\ w/o Refractory Guard & $-$0.3 [$-$1.5,+0.9] & +0.0 [$-$2.0,+2.0] & +0.2 [$-$0.3,+0.8] & +0.0 [+0.0,+0.0] & --- \\
 & vs.\ Log-Mean-Exp ($\beta{=}2$) & $-$0.7 [$-$3.0,+1.4] & $-$2.0 [$-$5.6,+1.2] & +0.4 [$-$0.2,+1.2] & $-$11.6$^{\downarrow\dagger}$ [$-$20.5,$-$4.3] & --- \\
 & vs.\ HoldFire ($\beta{=}1$) & $-$0.5 [$-$2.0,+1.0] & +2.0 [$-$0.4,+4.5] & $-$0.1 [$-$1.0,+0.7] & +0.0 [$-$4.2,+4.4] & --- \\
 & vs.\ HoldFire ($\beta{=}4$) & $-$1.5$^{\dagger}$ [$-$2.7,$-$0.4] & $-$0.8 [$-$2.8,+1.2] & $-$0.4 [$-$1.0,+0.2] & $-$1.4 [$-$4.5,+0.0] & --- \\
 & vs.\ Margin $\delta{=}1.5$ & $-$1.5 [$-$3.0,+0.0] & +0.0 [$-$2.4,+2.4] & $-$0.6 [$-$1.5,+0.1] & +0.0 [+0.0,+0.0] & --- \\
 & vs.\ 2-Stage Streamo Focal & +4.3$^{\dagger}$ [+1.0,+7.5] & $-$1.2 [$-$8.2,+5.6] & +1.9$^{\dagger}$ [+0.5,+3.3] & $-$5.8 [$-$13.7,+1.6] & --- \\
 & vs.\ 2-Stage Standard CE (150 steps) & +20.6$^{*}$ [+17.3,+23.8] & +19.2$^{\dagger}$ [+14.1,+24.4] & +1.0 [$-$0.5,+2.6] & +26.1$^{\uparrow *}$ [+16.0,+36.9] & --- \\
 & vs.\ 95/5 Data Split (2.56 ep.) & +0.1 [$-$1.6,+1.8] & +0.8 [$-$2.4,+4.0] & +0.5 [$-$0.5,+1.6] & +1.4 [+0.0,+4.5] & --- \\
\bottomrule
\end{tabular}
\caption{\textbf{Remaining primary Holm-family metrics and 6-bench excl.\ LiveSports CIs (companion to Table~\ref{tab:app_holm})} across all $8$ 4B/8B Main pairs and all $11$ 4B Ablation pairs: 3-Bench Proactive avg (StreamBench, OmniMMI, OVO-Fwd, primary), StreamBench (secondary sub-metric), 3-pillar OVO (primary), InterBench negative-stream FP ($N_{\mathrm{neg}}{=}69$, primary; $^{\downarrow}$ marks favorable lower FP for \textbf{HoldFire} while $^{\uparrow}$ marks higher FP than a mute/more-conservative reference), and 6-Bench Excl.\ LiveSports ($6$-pair Holm family per scale across Table~\ref{tab:main} baselines: 4B \textbf{HoldFire} beats all six at $p_{\mathrm{Holm}}{\le}0.0018$, while 8B beats five at $p_{\mathrm{Holm}}{\le}0.0136$, with $+1.2$ pp vs.\ 8B Streamo at $p_{\mathrm{boot}}{=}0.209$). Stars follow Table~\ref{tab:app_holm}.}
\label{tab:app_holm_extra}
\end{table*}

%% file: tables/tabA_pareto_30k.tex
\begin{table*}[t]
\centering
\scriptsize
\setlength{\tabcolsep}{2.2pt}
\begin{tabular}{llccc}
\toprule
\textbf{Backbone (20K)} & \textbf{Fair-Threshold Comparison} & \textbf{5-B (Fwd) (Abs.\ / $\Delta$, $p$)} & \textbf{PVQA (Abs.\ / $\Delta$, $p$)} & \textbf{IPIBench (Abs.\ / $\Delta$, $p$)} \\
\midrule
Qwen3-VL-4B & Std.\ CE+$b_{\mathrm{hor}}$ vs.\ Streamo+$b_{\mathrm{tuned}}$ ($-0.5$) & 45.4 vs.\ 42.4 (+3.0$^{\dagger}$, .0010) & 31.2 vs.\ 30.1 (+1.1, .0862) & 14.5 vs.\ 16.4 ($-$1.9$^{\dagger}$, .0018) \\
Qwen3-VL-4B & Std.\ CE+$b_{\mathrm{hor}}$ vs.\ AURA ($b{=}{-}1.0$, cooler) & 45.4 vs.\ 44.5 (+0.9, .3678) & 31.2 vs.\ 30.1 (+1.1, .0652) & 14.5 vs.\ 15.7 ($-$1.2$^{\dagger}$, .0388) \\
Qwen3-VL-4B & Std.\ CE+$b_{\mathrm{hor}}$ vs.\ AURA+$b_{\mathrm{tuned}}$ ($-0.5$) & 45.4 vs.\ 46.0 ($-$0.6, .5879) & 31.2 vs.\ 30.1 (+1.1, .1046) & 14.5 vs.\ 18.5 ($-$4.0$^{*}$, .0002) \\
Qwen3-VL-4B & Std.\ CE+$b_{\mathrm{hor}}$ vs.\ Fixed Focal ($b{=}0$) & 45.4 vs.\ 42.3 (+3.0$^{*}$, .0004) & 31.2 vs.\ 31.2 ($-$0.0, .9677) & 14.5 vs.\ 13.2 (+1.3$^{\dagger}$, .0198) \\
Qwen3-VL-4B & Std.\ CE+$b_{\mathrm{hor}}$ vs.\ VideoLLM-on.\ ($\theta{=}0.8$) & 45.4 vs.\ 38.1 (+7.3$^{*}$, .0002) & 31.2 vs.\ 30.9 (+0.3, .5133) & 14.5 vs.\ 7.1 (+7.4$^{*}$, .0002) \\
Qwen3-VL-4B & Std.\ CE+$b_{\mathrm{hor}}$ vs.\ Static Logit Adj.\ ($T{=}1$) & 45.4 vs.\ 42.8 (+2.6$^{\dagger}$, .0190) & 31.2 vs.\ 29.2 (+2.0$^{\dagger}$, .0026) & 14.5 vs.\ 22.6 ($-$8.1$^{*}$, .0002) \\
Qwen2.5-VL-7B & Std.\ CE+$b_{\mathrm{hor}}$ vs.\ Streamo+$b_{\mathrm{tuned}}$ ($-0.5$) & 39.7 vs.\ 37.5 (+2.1$^{\dagger}$, .0320) & 28.3 vs.\ 28.7 ($-$0.4, .5187) & 9.8 vs.\ 10.6 ($-$0.8, .0900) \\
Qwen2.5-VL-7B & Std.\ CE+$b_{\mathrm{hor}}$ vs.\ AURA+$b_{\mathrm{tuned}}$ ($-0.5$) & 39.7 vs.\ 41.9 ($-$2.2$^{\dagger}$, .0370) & 28.3 vs.\ 28.3 (+0.0, .9855) & 9.8 vs.\ 14.3 ($-$4.5$^{*}$, .0002) \\
Qwen2.5-VL-7B & Std.\ CE+$b_{\mathrm{hor}}$ vs.\ Fixed Focal ($b{=}0$) & 39.7 vs.\ 39.2 (+0.5, .6297) & 28.3 vs.\ 27.9 (+0.4, .4990) & 9.8 vs.\ 10.9 ($-$1.1$^{\dagger}$, .0194) \\
\midrule
Qwen2.5-VL-7B & Std.\ CE+$b_{\mathrm{tuned}}$ ($+2.75$) vs.\ Streamo ($b{=}0$) & 41.5 vs.\ 41.6 ($-$0.1, .9381) & 27.3 vs.\ 26.6 (+0.7, .2774) & 14.9 vs.\ 19.6 ($-$4.7$^{*}$, .0002) \\
Qwen2.5-VL-7B & Std.\ CE+$b_{\mathrm{tuned}}$ ($+2.75$) vs.\ Fixed Focal ($b{=}0$) & 41.5 vs.\ 39.2 (+2.3$^{\dagger}$, .0174) & 27.3 vs.\ 27.9 ($-$0.7, .2834) & 14.9 vs.\ 10.9 (+4.0$^{*}$, .0002) \\
\bottomrule
\end{tabular}
\caption{\textbf{Unfrozen-vision 20K threshold comparisons with absolute scores} ($20{,}000$ clips, distinct from Table~\ref{tab:q25_7b}'s frozen-ViT setup, $B{=}10{,}000$ paired bootstrap, IPIBench $N{=}3{,}738$ scored in 20K suites only). Holm adjustment spans the complete $160$-test sweep family ($20$ pairs $\times$ $8$ metrics: \textbf{5-B (Fwd)} [StreamBench, OmniMMI, PVQA, IPIBench, OVO-Fwd; windowed \& first-emit], all-suite avg, StreamBench, OmniMMI, OVO-Fwd, PVQA, and IPIBench), so $p{=}0.0010{\to}p_{\mathrm{Holm}}{=}0.101$ is marked $^{\dagger}$. Stars: $^{*}p_{\mathrm{Holm}}{<}0.05$, $^{\dagger}p_{\mathrm{boot}}{<}0.05$. Top block (9 rows) tests analytical $b_{\mathrm{hor}}$ (7/9 positive 5-B (Fwd) diffs, trailing tuned AURA on 7B by $-2.2$ pp, $p{=}0.0370$), and bottom block (2 rows) tests post-hoc $b_{\mathrm{tuned}}{=}{+}2.75$.}
\label{tab:app_pareto}
\end{table*}

%% file: tables/tabA_ls_controls.tex
\begin{table*}[t]
\centering
\scriptsize
\renewcommand{\arraystretch}{0.84}
\setlength{\tabcolsep}{4.0pt}
\begin{tabular}{llcccccc}
\toprule
\textbf{Scale} & \textbf{Full LiveSports-3K-CC ($N{=}1{,}702$) Inference Control} & \textbf{Win ($\uparrow$)} & \textbf{Cov.\ (\%)} & \textbf{Emits/m} & \textbf{Words/E} & \textbf{Dup ($\downarrow$)} & \textbf{3g-Rep ($\downarrow$)} \\
\midrule
\multirow{5}{*}{4B} & Standard CE + Horizon Bias (Table~\ref{tab:ls_river}A) & 60.6 & 99.5 & 20.2 & 171.0 & 37.6 & 42.9 \\
 & \quad + Post-Hoc Dedup (exact + 3g $\ge 0.50$) & 71.0 & 99.5 & 11.2 & 84.8 & 0.0 & 0.0 \\
 & \quad + 2s Cooldown + Post-Hoc Dedup & \textbf{72.3} & 99.0 & 8.5 & 69.4 & 0.0 & 0.0 \\
 & \quad + 10s Cooldown ($K{=}20$ frames @ 2 fps) & 70.4 & 97.9 & 3.6 & 32.8 & 2.0 & 2.9 \\
 & \textbf{HoldFire (Ours, $b{=}0$, no cooldown/dedup)} & 70.6 & 95.1 & 3.6 & 21.8 & 1.0 & 1.4 \\
\midrule
\multirow{5}{*}{8B} & Standard CE + Horizon Bias (Table~\ref{tab:ls_river}A) & 39.9 & 99.1 & 63.5 & 1349.9 & 68.0 & 83.3 \\
 & \quad + Post-Hoc Dedup (exact + 3g $\ge 0.50$) & 58.6 & 99.1 & 9.9 & 149.0 & 0.0 & 0.0 \\
 & \quad + 2s Cooldown + Post-Hoc Dedup & 63.8 & 99.0 & 7.7 & 116.8 & 0.0 & 0.0 \\
 & \quad + 10s Cooldown ($K{=}20$ frames @ 2 fps) & 64.0 & 91.3 & 3.1 & 55.7 & 1.5 & 4.3 \\
 & \textbf{HoldFire (Ours, $b{=}0$, no cooldown/dedup)} & \textbf{79.3} & 100.0 & 4.8 & 29.1 & 4.2 & 4.9 \\
\bottomrule
\end{tabular}
\caption{\textbf{Stronger inference-time controls on Full LiveSports-3K-CC ($N{=}1{,}702$, AB/BA via \texttt{Qwen3.8-27B}).} All Horizon Bias rows require commentary-only routing ($b{=}{+}1.8134$) and post-hoc rules; \textbf{HoldFire} runs natively at $b{=}0$. On 4B, 2s cooldown + dedup edges HoldFire ($72.3\%$ vs.\ $70.6\%$) at $3.2{\times}$ verbosity ($69.4$ vs.\ $21.8$ words/E), while 10s cooldown scores $70.4\%$ by blacking out rapid actions. On 8B, every control trails HoldFire by $15.3$--$20.7$ pp: dedup leaves $116.8$--$149.0$ words/E of truncated utterances, and 10s cooldown drops coverage to $91.3\%$ at $55.7$ words/E ($1.9{\times}$ HoldFire).}
\label{tab:app_ls_controls}
\end{table*}

%% file: tables/tabA_eos_eq4.tex
\begin{table*}[t]
\centering
\scriptsize
\renewcommand{\arraystretch}{0.84}
\setlength{\tabcolsep}{1.8pt}
\begin{tabular}{llcccccccc}
\toprule
\multicolumn{10}{l}{\textbf{(A) EOS-Matched Stage-2 Controls vs.\ HoldFire w/o Separate EOS} (150K, identical 90\% Stage-1 parents, 150 steps, \texttt{Qwen3.8-27B} judge)} \\
\midrule
\textbf{Scale} & \textbf{Variant / Control} & \textbf{StrmB.} & \textbf{Omni} & \textbf{PVQA} & \textbf{InterB.} & \textbf{OVO} & \textbf{RIVER} & \multicolumn{2}{c}{\textbf{Full LS-1702}} \\
 & & ($\uparrow$) & ($\uparrow$) & ($\uparrow$) & (Avg/FP) & ($\uparrow$) & (All-4/FP) & Win / Cov & Dup / W/E \\
\midrule
4B & HoldFire w/o EOS ($b{=}0$, 6B 56.1 / 7B 58.6) & 64.8 & 67.0 & 32.6 & 47.9 / 33.3 & 65.9 & 58.3 / 1.3 & 72.5 / 96.4 & 0.8 / 26.7 \\
\cmidrule(lr){1-10}
\multirow{10}{*}{8B} & HoldFire w/o EOS ($b{=}0$, 6B 56.6 / 7B 58.8) & 65.6 & 66.0 & 33.7 & 48.8 / 30.4 & 66.8 & 58.8 / 2.0 & 67.3 / 100.0 & 31.4 / 215.8 \\
 & 2-Stg Std.\ CE + EOS ($b{=}0$) & 34.4 & 25.0 & 25.4 & n/e$^{\dagger}$ & 66.9 & 6.0 / 38.2 & 15.3 / 19.6 & 22.9 / 8.7 \\
 & \quad + Horizon Bias ($b{=}{+}1.81$, comm.) & \multicolumn{6}{c}{\emph{commentary decode control (same weights as row above)}} & 65.5 / 96.7 & 33.6 / 103.2 \\
 & \quad + HB + 2s Cooldown (comm.) & \multicolumn{6}{c}{\emph{commentary decode control (same weights as row above)}} & 67.3 / 96.1 & 30.8 / 69.5 \\
 & \quad + HB + 10s Cooldown (comm.) & \multicolumn{6}{c}{\emph{commentary decode control (same weights as row above)}} & 67.3 / 88.6 & 2.2 / 19.3 \\
 & \quad + HB + Post-Hoc Dedup (comm.) & \multicolumn{6}{c}{\emph{deterministic exact+3g dedup (Table~\ref{tab:app_ls_controls})}} & 74.8 / 96.7 & 0.0 / 58.5 \\
 & \quad + HB + 2s + Post-Hoc Dedup (comm.) & \multicolumn{6}{c}{\emph{deterministic exact+3g dedup (Table~\ref{tab:app_ls_controls})}} & 75.5 / 96.1 & 0.0 / 46.3 \\
 & 2-Stg Streamo + EOS ($b{=}0$, 6B 46.7 / 7B 47.8$^{\ddagger}$) & 68.0 & 53.5 & 33.0 & 48.6 / 24.6 & 66.9 & 10.1 / 61.9 & 50.9 / 93.9 & 57.5 / 594.5 \\
 & \quad + 2s Cooldown (comm.) & \multicolumn{6}{c}{\emph{commentary decode control (same weights as row above)}} & 57.7 / 93.0 & 21.1 / 144.3 \\
 & \cellcolor{HFrow}\textbf{HoldFire (Unified, $b{=}0$, Table~\ref{tab:main})} & \cellcolor{HFrow}63.6 & \cellcolor{HFrow}66.0 & \cellcolor{HFrow}33.7 & \cellcolor{HFrow}48.7 / 30.4 & \cellcolor{HFrow}66.6 & \cellcolor{HFrow}58.3 / 2.0 & \cellcolor{HFrow}\textbf{79.3} / 100.0 & \cellcolor{HFrow}4.2 / 29.1 \\
\midrule
\multicolumn{10}{l}{\textbf{(B) Exact Proposition~\ref{prop:horizon} Eq.~\eqref{eq:bhor} $b^*$ Verification on Frozen Standard CE} ($4\text{B}\,{+}1.63$, $8\text{B}\,{+}1.68$ / $+1.32$ LS)} \\
\midrule
\textbf{Scale} & \textbf{Analytical Bias Variant} & \textbf{StrmB.} & \textbf{Omni} & \textbf{PVQA} & \textbf{OVO/Fwd} & \textbf{RIVER} & \textbf{InterB.} & \multicolumn{2}{c}{\textbf{LS-200}} \\
 & & ($\uparrow$) & ($\uparrow$) & ($\uparrow$) & ($\uparrow$) & (All-4/FP) & (Avg/FP) & Win / Cov & Dup / W/E \\
\midrule
4B & Std.\ CE + Eq.~\eqref{eq:bhor} $b^*$ ($+1.631$) & 61.2 & 57.0 & 32.9 & 68.6 / 77.0 & 20.5 / 39.4 & \multicolumn{3}{c}{\emph{InterBench \& LS-200 evaluated on 8B below}} \\
8B & Std.\ CE + Eq.~\eqref{eq:bhor} $b^*$ ($+1.678$ / $+1.320$ LS) & 67.6 & 54.0 & 34.6 & 66.4 / 75.5 & 31.4 / 13.4 & 47.9 / 23.2 & 43.0 / 95.0 & 74.4 / 1363.6 \\
\bottomrule
\end{tabular}
\caption{\textbf{8B EOS-matched Stage-2 controls and exact Eq.~\eqref{eq:bhor} $b^*$ verification.} \textbf{(A)} Separate reply-closing \texttt{EOS} CE cures within-emit truncation without inflating non-commentary tasks (4B/8B \emph{w/o EOS} already reach $56.1$/$56.6$ on 6-bench excl.\ LiveSports, with LS-200 Win $73.8\%$/$71.8\%$ yielding 7-bench $58.6$/$58.8$), yet cannot stop between-frame looping: 8B \emph{2-Stg Std.\ CE + EOS + HB} ($^{\dagger}$mute $b{=}0$ InterBench not evaluated) trails HoldFire by $-13.8$ pp Win ($65.5\%$ vs.\ $79.3\%$, $p{=}0.0002$) at $33.6\%$ dup, $+2\text{s}$ trails $-12.0$ pp ($67.3\%$, $30.8\%$ dup), $+10\text{s}$ trails $-12.0$ pp ($67.3\%$, $p{=}0.0002$) as coverage drops to $88.6\%$, and even adding Table~\ref{tab:app_ls_controls}'s deterministic post-hoc dedup ($0.0\%$ dup) still trails native $b{=}0$ HoldFire by $-4.5$ pp ($74.8\%$, $58.5$ W/E) and $-3.8$ pp with $+2\text{s}$ ($75.5\%$, $46.3$ W/E, both $p{=}0.0002$). Likewise, 8B \emph{2-Stg Streamo + EOS} (matching Streamo's micro-batch $\alpha_c$ at $5{\times}$ lower LR $2{\times}10^{-6}$, $^{\ddagger}$7B $47.8$ uses LS-200 $54.3\%$ matching Table~\ref{tab:main} rather than full LS-1702 $50.9\%$, InterBench Acc $44.7\%$/SC $80.1\%$ with $47.4\%$ live-commentary SC) reaches only $46.7$ 6-bench / $47.8$ 7-bench avg, loops $57.5\%$ on LS-1702 ($50.9\%$ Win), and trails $-21.6$ pp Win ($57.7\%$) at $5.1{\times}$ higher dup ($21.1\%$, $p{=}0.0002$) even with $+2\text{s}$ cooldown. \textbf{(B)} Exact i.i.d.\ Eq.~\eqref{eq:bhor} $b^*$ preserves strong single-event PVQA ($32.9$/$34.6$) yet is cooler than $\Delta$-free $b_{\mathrm{hor}}$ ($+2.28$), under-triggering RIVER ($20.5$/$31.4$ vs.\ $31.3$/$47.8$) while still looping $74.4\%$ ($1{,}363.6$ W/E) on 8B commentary (InterBench $42.8\%$ Acc, $80.9\%$ SC vs.\ HoldFire's $47.3\%$ Acc, $84.4\%$ SC).}
\label{tab:app_eos_eq4}
\end{table*}

%% file: tables/tabA_qual_25sport.tex
\begin{table*}[t]
\centering
\scriptsize
\renewcommand{\arraystretch}{0.84}
\setlength{\tabcolsep}{2.2pt}
\begin{tabular}{llccccc}
\toprule
\multicolumn{7}{l}{\textbf{(A) 25-Sport Three-Judge Overlap \& Standard Unigram (ROUGE-1) Overlap vs.\ Human ASR} ($100$ model-events, $194$ non-empty calls)} \\
\midrule
\textbf{Model / Reference} & \textbf{Words} & \textbf{R-1 P} & \textbf{R-1 R} & \textbf{R-1 F1} & \textbf{Agreement (194 calls)} & \textbf{Split} \\
\midrule
HoldFire-4B ($b{=}0$) & 21.2 & 32.2\% & 9.0\% & 12.2\% & Qwen vs.\ Claude: 77.8\% ($\kappa{=}0.551$) & 27 vs.\ 16 (balanced) \\
HoldFire-8B ($b{=}0$) & 22.5 & \textbf{40.9\%} & 13.0\% & \textbf{17.7\%} & Claude vs.\ GPT-4.1: 69.1\% ($\kappa{=}0.402$) & 56 vs.\ 4 (14:1) \\
Streamo-4B / 8B ($b{=}0$) & 1272 / 895 & 7.4\% / 8.9\% & 31.8\% / 35.8\% & 10.5\% / 11.3\% & Qwen vs.\ GPT-4.1: 65.5\% ($\kappa{=}0.364$) & 65 vs.\ 2 (32.5:1) \\
\texttt{GPT-4o} Ref.\ (ASR: 78.4w) & 341.0 & 10.4\% & \textbf{45.6\%} & 15.4\% & AB/BA: Qwen 88.7\% vs.\ GPT-4.1 71.1\% & --- \\
\midrule
\multicolumn{7}{l}{\textbf{(B) Four Verbatim 8B Commentary Cases on the 25-Sport Overlap} (Judges: Q = Qwen3.8, C = Claude-Sonnet-5, G = GPT-4.1)} \\
\midrule
\textbf{Sport (Role)} & \textbf{HF-8B (Q/C/G)} & \multicolumn{5}{p{9.6cm}}{\textbf{Verbatim Excerpt (HoldFire-8B vs.\ Streamo-8B \& \texttt{GPT-4o} Reference)}} \\
\midrule
Rowing (concise) & 11w (1/1/0) & \multicolumn{5}{p{9.6cm}}{\textbf{HF (\texttt{weje0qzycew:3}):} ``Princeton 1V, about a half boat of open water over Drexel.'' \textbf{Streamo} (2{,}831w, .5/1/0): repeats lead then drifts. \textbf{GPT-4o} (290w, Ref 98w): multi-paragraph recap.} \\
Cycling (on-topic) & 12w (1/.5/0) & \multicolumn{5}{p{9.6cm}}{\textbf{HF (\texttt{IUHC-fX1Hzk:11}):} ``I think the Canyon Grizzle is a great bike for this event.'' \textbf{Streamo} (2{,}267w, 0/0/0): off-topic break/weather loop. \textbf{GPT-4o} (520w, Ref 106w): lengthy essay.} \\
Basketball (failure) & 24w (1/0/0) & \multicolumn{5}{p{9.6cm}}{\textbf{HF (\texttt{BPtbZwNzSPs:5}):} ``And then he's going to get the ball. And then he's going to get it back...'' (generic). \textbf{Streamo} (253w, 1/0/0): generic loop. \textbf{GPT-4o} (731w, Ref 94w): full recap.} \\
Gymnastics (recall) & 14w (1/1/0) & \multicolumn{5}{p{9.6cm}}{\textbf{HF (\texttt{Z3l-r5k6FFQ:3}):} ``She's got a 10 point hole, so she's going to have to hit everything.'' \textbf{Streamo} (580w, 0/1/0): repeats clause with filler. \textbf{GPT-4o} (241w, Ref 40w): verbose play-by-play.} \\
\bottomrule
\end{tabular}
\caption{\textbf{25-sport qualitative commentary audit and three-judge verbosity analysis} (seed \texttt{20261220}, $25$ sports). \textbf{(A)} Relative to Human ASR ($78.4$ words/event), \textbf{HoldFire-8B} ($22.5$ words) attains $3.9{\times}$ higher unigram precision than verbose $341$-word \texttt{GPT-4o} references ($40.9\%$ vs.\ $10.4\%$) and higher F1 ($17.7\%$ vs.\ $15.4\%$) at lower recall ($13.0\%$ vs.\ $45.6\%$), while \texttt{GPT-4.1} overrides both \texttt{Qwen3.8-27B} ($65{:}2$) and \texttt{claude-sonnet-5} ($56{:}4$) in favor of long \texttt{GPT-4o} paragraphs. \textbf{(B)} Verbatim excerpts highlight concise grounding (Rowing, Cycling) alongside honest failures (generic repetition in Basketball, single-sentence recall tradeoff in Gymnastics).}
\label{tab:app_qual}
\end{table*}